\documentclass[letterpaper,twocolumn,10pt]{article}
\usepackage{usenix}

\usepackage{tikz}
\usepackage{amsmath}
\usepackage[normalem]{ulem} %
\usepackage{xspace}     %
\usepackage{listings}   %
\usepackage{tikz}       %
\usepackage{pifont}     %
\usepackage{setspace}   %
\usepackage{multirow}   %
\usepackage{booktabs}
\usepackage{array}      %

\ifdefined\hidedel
  \newcommand{\del}[1]    {}
\else
  \newcommand{\del}[1]    {{\color{gray}\sout{#1}}}
\fi

\newcommand{\name}{\textsc{KVCC}\xspace}

\newcommand{\kvt}       {KV cache optimization\xspace}
\newcommand{\kvts}      {KV cache optimizations\xspace}

\newcommand{\ir} {IR program\xspace}
\newcommand{\irs} {IR programs\xspace}

\newcounter{fillmenum}

\newcounter{packednmbr}
\newenvironment{packedenumerate}{%
	\begin{list}{\thepackednmbr.}{%
			\usecounter{packednmbr}%
			\setlength{\itemsep}{0.5pt}%
			\addtolength{\labelwidth}{-4pt}%
			\setlength{\leftmargin}{2ex}%
			\setlength{\listparindent}{\parindent}%
			\setlength{\parsep}{1pt}%
			\setlength{\topsep}{0pt}%
		}%
		}{%
	\end{list}%
}
\newenvironment{packeditemize}{%
	\begin{list}{$\bullet$}{%
			\setlength{\itemsep}{0.5pt}%
			\addtolength{\labelwidth}{-4pt}%
			\setlength{\leftmargin}{2ex}%
			\setlength{\listparindent}{\parindent}%
			\setlength{\parsep}{1pt}%
			\setlength{\topsep}{2pt}%
		}%
		}{%
	\end{list}%
}

\newcommand{\tightsection}[1]{%
	\vspace{-0.25cm}%
	\section{#1}%
	\vspace{-0.1cm}%
}

\newcommand{\tightsubsection}[1]{%
	\vspace{-0.27cm}%
	\subsection{#1}%
	\vspace{-0.1cm}%
}

\newcommand{\eg}    {{\it e.g.,}\xspace}
\newcommand{\ie}    {{\it i.e.,}\xspace}

\newcommand{\mypara}[1]        {\vspace{0.02cm}\noindent{\bf {#1}:}~}

\newcommand{\myparaq}[1]       {\vspace{0.05cm}\noindent{\bf {#1}?}~}

\definecolor{codegreen}  {rgb}{0,0.6,0}
\definecolor{codepurple} {rgb}{0.58,0,0.82}

\definecolor{backcolour} {rgb}{0.96,0.96,0.96}
\definecolor{codegray}   {rgb}{0.5,0.5,0.5}
\definecolor{deepblue}   {rgb}{0,0,0.6}
\definecolor{deepred}    {rgb}{0.6,0,0}
\definecolor{deepgreen}  {rgb}{0,0.5,0}
\lstdefinestyle{mystyle}{
	backgroundcolor=\color{backcolour},
	commentstyle=\color{codegreen},
	morekeywords={self, True},
	keywordstyle=\color{deepblue},
	numberstyle=\tiny\color{codegray},
	emph={MyClass,__init__,EncodingType,Image},
	emphstyle=\color{deepred},
	stringstyle=\color{deepgreen},
	basicstyle=\ttfamily\footnotesize,
	breakatwhitespace=false,
	breaklines=true,
	captionpos=b,
	keepspaces=true,
	numbers=left,
	numbersep=5pt,
	showspaces=false,
	showstringspaces=false,
	showtabs=false,
	tabsize=1
}

\lstdefinestyle{figstyle}{
	style=mystyle,
	basicstyle=\ttfamily\fontsize{7}{8.4}\selectfont,
	numbers=none,
	breaklines=false,
	aboveskip=1pt,
	belowskip=1pt,
	xleftmargin=2pt,
	framexleftmargin=2pt,
	columns=fixed,
	basewidth=0.5em,
	deletekeywords={reduce},
	escapeinside={(*@}{@*)}
}

\newcommand{\mycaption}[3]{
	\begin{spacing}{0.95}
		\caption{
			\label{#1}
			{\bf #2. }
			{\it \small #3}
		}
	\end{spacing}
}

\newcommand{\vminfive}       {\vspace{-5pt}}
\newcommand{\vminten}        {\vspace{-10pt}}
\newcommand{\vminfifteen}    {\vspace{-15pt}}
\newcommand{\vmintwenty}     {\vspace{-20pt}}

\begin{document}

\date{}

\title{\name: Compiling KV Cache Optimizations into Production Inference Engines}

\author{
{\rm Yuyang Huang$^{1,3}$\thanks{Part of this work was done during an internship at Tensormesh Inc.}\ \quad Yuhan Liu$^{1}$\thanks{Work done while at University of Chicago.}\ \quad Rui Zhang$^{2,3}$ \quad Junchen Jiang$^{1,3}$}\\[2pt]
$^{1}$University of Chicago \quad $^{2}$University of California, Santa Cruz \quad $^{3}$Tensormesh Inc.
}

\maketitle

\begin{abstract}
\emph{\kvts}, \ie methods that modify the shape, data type, or content of the KV cache of LLMs, show large throughput gains and latency reductions in their research prototypes, yet they rarely make their way into production serving engines (\eg vLLM, SGLang).
The reason is twofold. First, researchers face a steep learning curve to rewrite the methods with the engine internals. Second, each optimization injects additional logic into the serving engines; accepting careless designs for it causes maintenance overhead and slowdown.

To close this gap, our key insight is that, despite their diversity, \kvts can be \emph{composed from one small set of fundamental operations},
each of which can be implemented once for each serving engine as a plugin, \emph{without changes to its source code}.
We build \name, the first complete system (DSL, compiler, and runtime) that compiles PyTorch-like code written for \kvts into programs that run in \emph{unmodified} serving engines.
\name \emph{separates the development complexity of \kvts from that of the serving engines}: engines focus on extreme {\em system performance} on each model and hardware, while \kvts keep exploring optimization {\em algorithms}.
We implement \name on vLLM and SGLang, and evaluate it with 14 methods on a wide range of workloads and model architectures.
Compared with the methods' hand-written integrations in these engines, \name \emph{matches or exceeds} their throughput with 22--631$\times$ fewer lines of code.
\name also helps \kvts with no prior hand-written integration achieve up to 3.3$\times$ higher output throughput.
\end{abstract}

\section{Introduction}%
\label{sec:intro}

\begin{figure}[t]
  \centering
  \includegraphics[width=\linewidth]{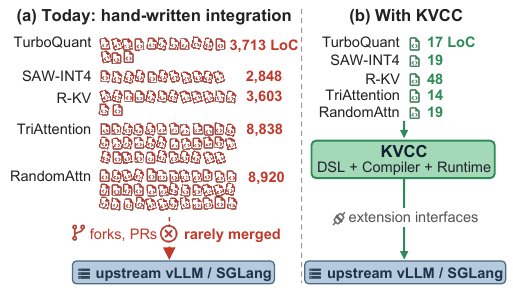}
  \vmintwenty
  \mycaption{fig:intro-comparison}{\kvts with and without \name}{
  }
\vminfifteen
\end{figure}

\vminfive

The size of the KV cache has become the culprit of high inference cost seen by enterprises these days. 
As modern LLMs take millions of tokens as context, the KV cache, whose size grows linearly with context length, can take more GPU memory than the model weights, which directly limits the number of concurrent requests and the token generation throughput per GPU.
To alleviate this pressure, researchers have made remarkable progress since 2023 to reduce the size of the KV cache~\cite{kivi, snapkv, turboquant} and to enable more reuse across requests~\cite{cacheblend, epic, promptcache}.
We refer to the methods that \emph{modify the shape, data type, or content of the KV cache} as \emph{\kvts}.\looseness=-1

Despite the significant performance benefits showcased by these \kvts through their research prototypes, few of them have landed in production systems at scale. We believe that the reason is twofold.

First, from the researchers' perspective, integrating a \kvt into a serving engine often comes with a steep learning curve.
In the research prototypes, the KV cache is a single contiguous tensor, and a \kvt is often contained in one function of dozens of lines; in a production-level serving engine, the KV cache is split into fixed-size blocks~\cite{vllm}, and its lookup, read, and write are managed by multiple core modules, such as the attention backend, the KV cache manager, and the scheduler. Researchers thus need to spend far more time trying to understand serving engine internal semantics than actually expressing their own methods. 

Second, from the serving engines' perspective, the nature of \kvts conflicts with the design goals of serving engines.
Serving engines adapt fast to new models and hardware by relying on {\em fixed invariants} across modules (\eg the KV cache of a request only grows by appending tokens), which \kvts often break (\eg token eviction methods evict tokens from the middle of the context). Each \kvt thus injects additional logic into many core modules on the critical path of production-level serving engines, whose complexity already grows rapidly with newer models and hardware. Accepting this logic would cause unnecessary maintenance overhead and slowdown, so few pull requests (PRs) to upstream are merged (\S\ref{subsec:mot-pr}).\looseness=-1

Since these \kvts are hard to merge, researchers naturally start to build their own \emph{heavily modified} serving engines, with their own memory manager, scheduler, or attention kernels to manage a KV cache whose size or precision is no longer uniform across tokens, heads, or layers.
Each of them serves a specific method~\cite{diffkv, jenga, kvcompress, sawint4code, rkvcode, triattentioncode, randomattentioncode, cacheblendcode} or one category of methods, such as token eviction~\cite{tangram, vtoken} or sparse attention~\cite{vortex, spin}.
However, this approach repeats the effort for each new \kvt and each new serving engine.
More importantly, it further \emph{widens} the gap: production systems still deploy the mainstream serving engines, which keep evolving, while each modified serving engine stays at the version it was built on.\looseness=-1

To close this gap, a \kvt should run on the serving engines that production deploys, \emph{with no change to their source code}. 

To achieve this, our first insight is that, although \kvts look very diverse, they are essentially \emph{data-parallel programs}: they apply the same computation to many elements of a tensor at once. For instance, a token eviction method scores every token and frees the tokens with low scores, and a quantization method rounds the elements of each group in the same way.
Such programs are known to be \emph{composable from a few fundamental computation operations}, such as map, reduction, and indexing~\cite{blelloch1990vector, moreland2015exascale, futhark} (\S\ref{subsec:mot-diversity}).
More importantly, these operations are intrinsic to \kvts, hence \emph{independent of the serving engine}. 

Our second insight is that, although a \kvt spans several modules of the serving engine, the data that its computation operations read and write boils down to only a few \emph{engine states}, such as the KV cache content, which tokens each layer and each head holds and in which format, and the query vectors.
Moreover, each read or write operation on the engine states, which we refer to as a \emph{state operation}, is \emph{local}: it only needs the data that \emph{a single module} already holds. For example, extracting the query vectors only involves the attention backend, and freeing the blocks of evicted tokens only involves the KV cache manager.
Thanks to this locality, \emph{each state operation can access this state without modifying the source code of the serving engine}, as a plugin, through the module's extension interface.
Such an extension interface is commonly available in various production-level serving engines~\cite{vllmplugins, sglanghooks} and is widely used for module-level customization, such as supporting a new attention kernel in the attention backend, and is thus stable. 
\looseness=-1

With these two insights, we implement each operation \emph{once} for each serving engine \emph{as a plugin}, and each \kvt built from them can {\em run on all of them}.
We thus present \name (Figure~\ref{fig:intro-comparison}), a domain-specific language (DSL), a compiler, and a runtime that turn a \kvt written in PyTorch-like code into programs that run \emph{on unmodified serving engines}.
The DSL allows users to use the KV cache as one contiguous tensor, and declaratively use the engine states, such as the query vectors, without worrying about underlying state management (\S\ref{subsec:design-dsl}).  
The runtime manages the data that a \kvt needs between the modules, so that the implementation of each operation stays stateless and manages no data of the methods.
With \name, \emph{the development complexity of \kvts is decoupled from that of the serving engine}.\looseness=-1

However, building such a system raises three key challenges.
First, \emph{operation placement}: where and when should a computation operation run, when its inputs come from several modules?
\name tracks the data dependencies, and places each computation operation in the earliest stage where all of its inputs are available (\S\ref{subsec:design-compilation}).
Second, \emph{data management}: \kvts create, remove, and modify data in the engine-managed memory pool, yet the engine assumes an append-only KV cache.
\name manages this data through the state operations, and further plans and reclaims the memory that the \kvts use (\S\ref{subsec:design-compilation}, \S\ref{subsec:design-data-optimization}).
Finally, \emph{execution efficiency}: a correct program can still be slow, so
\name applies system-level optimizations, such as operator fusion and algebraic rewriting (\S\ref{subsec:design-exec-optimization}).\looseness=-1

To the best of our knowledge, \name is the \emph{first system} that compiles each \kvt, of \emph{multiple categories}, from one program and runs it in \emph{multiple} unmodified serving engines.
We implement \name on upstream vLLM and SGLang, and our key contributions are:\looseness=-1
\begin{itemize}
 \item The insight that \kvts can be composed from one small set of computation and state operations, and that each state operation runs as a plugin, with no change to the engine source code;
 \item \name, a DSL, compiler, and runtime that run \kvts on unmodified serving engines and separate their concerns and complexity from those of the serving engine;
    \item An evaluation of 14 methods: \name does not change any engine source files, matches or exceeds the throughput of hand-written integrations with 22--631$\times$ fewer lines of code, and gives \kvts with no prior hand-written integration up to 3.3$\times$ higher output throughput than the~full~KV~cache.
\end{itemize}

\newpage
\tightsection{Background \& Motivation}
\label{sec:motivate}

\subsection{\kvts}
\label{subsec:bg-kvt}

\mypara{KV cache in LLM serving}
LLM inference with a Transformer~\cite{transformer} has two phases: the \emph{prefill phase} processes the input context in one forward pass, and the \emph{decode phase} generates the output tokens one at a time.
To avoid recomputation, the LLM stores the key (K) and value (V) tensors of every past token, in every layer and KV head, as the \emph{KV cache}.
With respect to the KV cache, a request passes four \emph{stages}: \emph{pre-prefill}, before the LLM processes the context, and, in each step, \emph{write}, when the K and V of the new tokens enter the KV cache, \emph{attend}, when the attention reads the query (Q) vectors and the KV cache, and \emph{post-forward}, after the forward pass.

\mypara{How serving engines manage the KV cache}
Modern serving engines (\eg vLLM~\cite{vllm} and SGLang~\cite{sgl}) manage the KV cache in a \emph{blocked} format.
They pre-allocate a memory pool in GPU memory for the KV cache of all requests (\ie the \emph{KV cache pool}), split it into fixed-size \emph{KV blocks},
and keep a block table for each request that maps token positions to physical blocks.
A request's KV cache is handled by three modules: the \emph{scheduler} admits a request only when the pool has enough free KV blocks, and preempts requests when it runs out; the \emph{KV cache manager} allocates KV blocks and records them in the block table; and the \emph{attention backend} reads and writes the KV cache through this table.

\mypara{Why memory footprint limits throughput}
The KV cache of a request grows linearly with its context length, and its memory footprint typically bounds the \emph{effective batch size} and thus the decode throughput.
For example, Qwen3-8B's KV cache in BF16 needs 144~KB per token~\cite{qwen3}, so
on an 80~GB H100 GPU, the $\sim$64~GB left besides model weights can hold at most 14 concurrent requests with 32K-token contexts, more than 20$\times$ below the batch size (\ie about 300) at which decode becomes compute-bound~\cite{roofline}.
Once the pool is full, new requests wait in the queue or preempt others.

\mypara{\kvts}
To shrink this footprint and/or to reuse more KV cache across requests, recent works propose \kvts, \ie methods that modify the shape, data type, or content of the KV cache, in three categories:

\begin{packeditemize}
\item \emph{Quantization} stores each element of the KV cache in fewer bits (\eg 2 or 4 bits instead of 16).
KIVI~\cite{kivi} quantizes the KV cache to 2 bits, enabling up to 4$\times$ larger batch sizes and 2.35--3.47$\times$ higher throughput.
\item \emph{Token eviction} keeps only a budget of \emph{important} tokens in the KV cache and evicts the rest.
SnapKV~\cite{snapkv} scores each token by the attention from an observation window at the end of the prompt, which speeds up generation by 3.6$\times$ and reduces the memory footprint by 8.2$\times$.
\item \emph{Non-prefix reuse}~\cite{cacheblend, promptcache, epic} reuses the precomputed KV caches of multiple text chunks (\eg retrieved documents in RAG) even when they are not a prefix of the input:
it concatenates them, and recomputes a small subset of tokens to restore the cross-chunk attention, reducing the time-to-first-token (TTFT) by 2.2--3.3$\times$.
\end{packeditemize}

\tightsubsection{Few methods reach production engines}
\label{subsec:mot-pr}

Despite these gains, \kvts are rarely integrated into production serving engines, for two reasons.

\mypara{Most \kvts are never written for a serving engine}
First, researchers prototype \kvts in research frameworks such as HuggingFace Transformers~\cite{hftransformers}, where the KV cache is \emph{one contiguous tensor} for each layer.
In a serving engine, the same KV cache is scattered over KV blocks across three modules (\S\ref{subsec:bg-kvt}).
Hence, an integration is not a simple translation of the prototype but a rewrite with the engine's semantics, which researchers rarely attempt.
Of the 128 \kvts in a public survey~\cite{awesomekvcompression},\footnote{We exclude model architectures and sparse attention methods, which do not modify the KV cache, and search the PRs of both engines for each remaining method's name and arXiv ID, checking the matches by hand.} only 11 (9\%) raise a PR in either engine.

\mypara{The few that are attempted are rarely merged}
Second, we study the PRs opened in vLLM and SGLang between November 2024 and May 2026 (methodology and full results in Appendix~\ref{sec:appendix-pr}).
Of the 42{,}454 PRs opened in the two engines during this period, only 50 (0.12\%) try to add a \kvt, and only 8 of the 50 (16\%) are merged.
All 8 merged PRs implement quantization; \emph{none} for token eviction, low-rank compression, or non-prefix reuse is merged.

\myparaq{Why are \kvts hard to merge}
The reason is that the nature of \kvts conflicts with the design goals of serving engines.

First, serving engines strive to adapt quickly to new model architectures and new hardware by relying on \emph{fixed invariants}, whereas \kvts need \emph{flexible} operations that depend on the KV cache content at runtime.
For example, the scheduler, the KV cache manager, and the attention backend all assume that a request's KV cache only grows by appending tokens and is only freed in whole KV blocks, yet token eviction methods (\eg SnapKV~\cite{snapkv}) evict individual tokens from the middle of the context.
Supporting this requires the KV cache manager to move and compact the kept tokens, the attention backend to skip the evicted ones, and the scheduler to count only the kept tokens.
Since such invariants are shared across modules, a \kvt PR cannot stay in one module: 30 of the 50 PRs (60\%) change at least three \emph{core modules} (\ie modules that every request passes through), with a median of 1{,}018 lines of code (LoC).

Second, and more importantly, these core modules are on the \emph{critical path of serving}: a \kvt adds operations to the KV write and the attention of \emph{every} decode step, so a suboptimal implementation slows down every request that the engine serves.
Thus, a \kvt PR must be correct across many core modules, add minimal overhead to normal inference, and keep working as the engine evolves; maintainers can be reluctant to accept it.

\mypara{Modified serving engines widen the gap}
Researchers thus build their own \emph{heavily modified} serving engines, each for one method~\cite{diffkv, kvcompress} or one category of methods~\cite{tangram, vtoken}.
However, each new \kvt or new serving engine repeats this effort and thus does not scale well, and each modified serving engine stays at the engine version it was built on, while mainstream serving engines keep evolving.

\tightsubsection{Few operations, each local to one module}
\label{subsec:mot-diversity}

This raises the question: \emph{can \kvts get the flexibility that they need with the serving engine intact}?

A natural starting point is the \emph{extension interfaces} that serving engines already expose, which let a developer extend a module without changing its source code.
However, each extension interface covers only \emph{one} module, while a \kvt spans several (\S\ref{subsec:mot-pr}).
Hence, a whole \kvt is not the right unit to integrate, so we take a closer look at what \kvts are~made~of.

\mypara{Insight 1}
\emph{\kvts can be expressed with a small set of fundamental computation operations.}
At first glance, each \kvt has its own algorithm and needs a full new implementation.
Yet, every \kvt is essentially \emph{data-parallel}: it applies each step of its computation to many elements at once along the dimensions of the KV cache (layer, head, token, and channel).

Such a data-parallel computation is known to be buildable from a small set of primitives~\cite{blelloch1990vector, mapreduce, moreland2015exascale, futhark}, which we refer to as \emph{computation operations}, in three classes: \emph{map}, which applies the same function to each element (\eg rounding); \emph{reduction}, which combines the elements along one dimension into one value (\eg a sum); and \emph{indexing}, which selects, reads, or writes the elements at given positions (\eg top-k).

Table~\ref{tab:mot-ops} decomposes four representative \kvts in this way.
For example, SnapKV multiplies each Q vector of the observation window with each key of the prompt (map), sums the products into attention scores and sums the scores over the observation window (reduction), and selects the highest-scoring tokens to keep (indexing).
KIVI has a different goal, yet it can be built from the same three classes.
CacheBlend also re-runs model layers on the tokens that it recomputes, yet these layers are built from maps and reductions.
The same holds for all 14 evaluated methods (Appendix~\ref{sec:appendix-programs}).

\begin{table}[t]
\centering
\small
\setlength{\tabcolsep}{2.5pt}
\begin{tabular}{@{}llccc@{}}
\hline
Method & Stages & Map & Reduction & Indexing \\
\hline
QuaRot~\cite{quarot}     & write, attend               & \ding{51} & \ding{51} &           \\
KIVI       & post-forward                 & \ding{51} & \ding{51} & \ding{51} \\
SnapKV     & attend, post-forward         & \ding{51} & \ding{51} & \ding{51} \\
CacheBlend & pre-prefill                 & \ding{51} & \ding{51} & \ding{51} \\
\hline
\end{tabular}
\mycaption{tab:mot-ops}{Operations of four \kvts}{
 Different \kvts act at different stages, yet are built from the same set of computation operations.}
\vminten
\end{table}

\mypara{Insight 2}
\emph{The engine state that this computation reads and writes is of a few kinds, and each read or write is local to one module of the serving engine.}
A whole \kvt spans several modules of the serving engine (\S\ref{subsec:mot-pr}).
Yet, the data that its computation operations read and write boils down to a few kinds of engine state: the KV cache content, which tokens each layer and each head holds and in which format, the Q vectors, and the KV caches of earlier requests.
Moreover, each read or write operation on this state is \emph{local}: it only needs the data that \emph{a single module} already holds.
For example, in SnapKV, recording the Q vectors only involves the attention backend, and freeing the KV blocks of the evicted tokens only involves the KV cache manager.

We refer to each such read or write as a \emph{state operation}; there are only seven state operations, one or two for each kind of engine state (\S\ref{subsec:design-compilation}).
These operations' locality allows us to access the engine state and implement them as plugins through the extension interface of the corresponding module, \emph{without modifying the source code of the serving engine} (Appendix~\ref{sec:appendix-data-classes}, Table~\ref{tab:appendix-state-op-interfaces}).
The computation operations, which reach the serving engine only through the state operations, can then run in any extension interface.\looseness=-1

\mypara{Integrate operations, not methods}
These two insights lead to a new approach to integrating \kvts into serving engines: instead of implementing \emph{each \kvt}, \emph{each fundamental operation}, \ie each computation or state operation, is implemented once for each serving engine, through its extension interfaces, and each \kvt is realized by \emph{composing} them.
Moreover, this set of operations is intrinsic to \kvts, so it stays the same across serving engines.
In this way, the serving engine's source code stays untouched, a new \kvt no longer repeats the effort, and a new serving engine only needs an implementation of these operations to support all \kvts.\looseness=-1

\mypara{Challenges}
Yet, this only solves the serving-engine half of the problem.
Writing a \kvt directly with the fundamental operations, especially the state operations, \emph{does not lower the learning curve}: researchers still split each method by hand into pieces for different stages (\eg SnapKV records the Q vectors during attention, but evicts tokens after the forward pass), and manage the data in between.

Ideally, researchers focus only on the algorithm of their \kvts (\ie computation), and the system handles the state and memory management.
However, building such a system raises three challenges.
First, \emph{operation placement}: a state operation runs at the stage (\S\ref{subsec:bg-kvt}) where its module holds the data, but the system must decide where each computation operation runs when its inputs come from several stages (\S\ref{subsec:design-compilation}).
Second, \emph{data management}: \kvts create, remove, and modify data in the KV cache pool, yet the pool assumes an append-only KV cache (\S\ref{subsec:design-data-optimization}).
Finally, \emph{execution efficiency}: running each operation as its own kernel adds launches and round trips to GPU memory in every step (\S\ref{subsec:design-exec-optimization}).

\tightsection{\name Design Principle}%

\label{sec:design-intro}

\begin{figure}[t]
  \centering
  \includegraphics{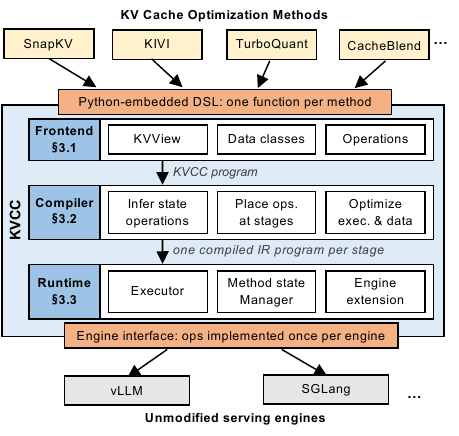}
  \vminfifteen
  \mycaption{fig:system-diagram}{\name overview}{
  A researcher writes a \kvt once, as one function in the Python-embedded DSL.
  The compiler turns it into one program for each stage, which the runtime executes in unmodified serving engines.
  }
  \vminten
\end{figure}

At a high level, \name consists of three parts, illustrated in Figure~\ref{fig:system-diagram}: a frontend domain-specific language (DSL), a compiler, and a runtime.
The frontend DSL in \name allows a user to write a \kvt as a Python function, providing a \emph{virtual view} that shows the KV cache of one request as one contiguous tensor based on a small set of fundamental operations (\S\ref{subsec:design-operations}).
The compiler (\S\ref{subsec:design-compilation}) lowers the \kvts written in the frontend DSL into a graph of fundamental operations, places each operation at a stage (\S\ref{subsec:bg-kvt}, \eg the write of new tokens or the attention of each step), and emits one intermediate representation (IR) program for each stage, which addresses \emph{operation placement}.
For \emph{execution efficiency} and \emph{data management}, \name also applies a series of execution optimizations (\S\ref{subsec:design-exec-optimization}) and plans the memory that the \kvts need (\S\ref{subsec:design-data-optimization}).
Finally, \name's runtime (\S\ref{subsec:design-runtime}) executes the \irs inside the serving engine through its extension interfaces, and carries the data that the \kvts need between the modules.

\tightsubsection{\name Domain-Specific Language}%
\label{subsec:design-dsl}
\label{subsec:design-kv-view}
\label{subsec:design-operations}

\name provides a Python-embedded domain-specific language (DSL) for \kvts, which consists of KVView, data classes, and frontend operations.

\mypara{KVView}
Inspired by several prior works~\cite{vortex, vtensor}, instead of making researchers write against complex serving engine internals, \name exposes a virtual view of the KV cache called \emph{KVView}, which \emph{describes} the KV cache that a request has.
From the users' perspective, it virtualizes the KV cache of one request as one contiguous tensor, so users need not worry about paged attention (\ie physical KV blocks scattered across the KV cache pool) or keeping the request's block table consistent (\S\ref{subsec:bg-kvt}).

\mypara{Data classes}
Some methods also read data that is not in the KV cache, such as the query (Q) vectors of recent tokens (\eg SnapKV~\cite{snapkv} and PyramidKV~\cite{pyramidkv}) or a codebook (\eg TurboQuant~\cite{turboquant}).
Hence, \name exposes this data as virtual data classes in the same way: users declare what the method reads, without worrying about managing the extra data type. Without them, for example, users need to dive into the serving engine to extract and keep Q vectors, whose memory space normal inference simply overwrites.

Example virtual data classes are (shown as type annotations~in~Figure~\ref{fig:snapkv-program}):
\begin{itemize}
  \item \texttt{QWindow}: the Q vectors of the last $W$ tokens.
  \item \texttt{Evidence}: the result of a reduction, for example one score for each token; a method can accumulate it over steps.
  \item \texttt{Selection}: a set of positions along one dimension (token or channel), such as the result of \texttt{topk}.
\end{itemize}

\mypara{Frontend operations}
Following \S\ref{subsec:mot-diversity}, \name provides the following computation operations in three classes:

\begin{itemize}
  \item \emph{Map}: \texttt{map}, which applies one function to each element, or to each aligned pair of elements (\eg a scale, a rounding, or a type cast).
 It also overloads the standard arithmetic operators (\eg \texttt{+}, \texttt{-}, \texttt{*}, and \texttt{/}) of all data classes.
 \item \emph{Reduction}: \texttt{reduce}, which combines the elements along a dimension, or within a sliding window along it, into one value (\eg the sum of the attention that a token receives over all Q vectors), and \texttt{scatter\_reduce}, which combines groups of elements into one value for each group (\eg merging the KV cache of several tokens into one kept token).
  \item \emph{Indexing}: \texttt{gather}, which keeps the elements at given positions, \texttt{cat}, which concatenates KVViews, and \texttt{topk}, which returns the positions of the $k$ largest elements.
\end{itemize}
Furthermore, even though the following two operations can be derived from the map and reduction operations, we still keep them as separate standalone ones.
First, \name exposes the bilinear operation \texttt{score\_reduce}, a matrix multiplication followed by a reduction (\eg for attention scores), because libraries like FlashInfer~\cite{flashinfer} and FlashAttention~\cite{flashattention} provide faster kernels than a map-reduce derivation.
Second, \name also exposes \texttt{forward} and reuses the serving engine's existing model forward implementation, so that neither \name nor the users need to rewrite the model forward logic.
All of these are computation operations. \name hides the state operations from the users: the compiler infers them from the data classes (\S\ref{subsec:design-compilation}), so the users never manage the state of the serving engine.

Derived from all these computation operations, \name also provides a list of helper functions that are commonly used across methods as \name's standard library, \eg \texttt{quantize}, \texttt{pairwise\_cos}, and \texttt{attn\_mass} (full details in Appendix~\ref{sec:appendix-data-classes}).
Moreover, \name provides a public registry for users to extend or replace the current implementations with their own. 

\begin{figure}[t]
  \centering
  \includegraphics[width=\columnwidth]{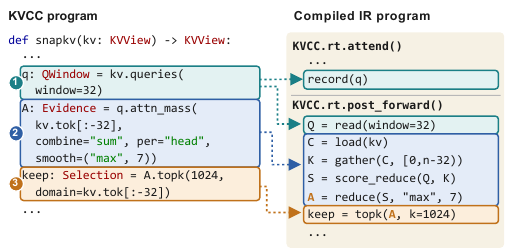}
  \vminfifteen
  \mycaption{fig:snapkv-program}{A \name program and its compiled \irs}{
 A snippet of the SnapKV \name program (left) and of its compiled \irs (right), whose two entry points the engine integration calls.
  \protect\ding{202}~The compiler infers the state operations \texttt{record} and \texttt{read} from the \texttt{QWindow} data class.
  \protect\ding{203}~It lowers the helper \texttt{attn\_mass} to the computation operations.
  \protect\ding{204}~It places operations according to data dependencies: \texttt{record} is pinned to attend, and \texttt{topk} follows its input \texttt{A} (in orange) to post-forward.}
  \vminten
\end{figure}

We refer to a function that users write in this DSL to express a \kvt as a {\em \name program}: it \emph{describes} how to update the KV cache of a request.
Figure~\ref{fig:snapkv-program} (left) shows a snippet of the SnapKV \name program.

\tightsubsection{\name Compiler}%
\label{subsec:design-compilation}

To turn a \name program into programs that a serving engine can execute, the compiler must close the gap between the DSL and the serving engine, which comes down to three questions: (1) which serving engine state the program needs, (2) which operations to put on this state, and (3) at which stage in the request lifecycle each operation runs.
The compiler answers the first two by inferring the state operations, and the third by placing every operation at a stage.

\mypara{Serving engine state}
In the context of \name, we consider the following four kinds of data as serving engine state: (1) the KV cache content, (2) the \emph{manifest} of each request's KV cache, \ie which tokens each layer and each head holds and in which format they are stored, (3) the request's Q vectors that the attention computation needs at each step, and (4) the stored KV caches of earlier requests.

\mypara{State operations}
For each kind, we have one or two operations to read or change it. \texttt{load} and \texttt{store} read and overwrite the KV cache content. \texttt{read\_manifest} returns the current manifest, and \texttt{commit\_manifest} publishes a new manifest, upon which the serving engine frees the blocks that hold no kept token (\S\ref{subsec:design-data-optimization}). The attention of the following steps then reads the KV cache as the published manifest describes. \texttt{record} and \texttt{read} save and read the Q vectors. \texttt{match} returns the stored KV caches that cover the tokens of a request.
For a \name program to apply the correct side effects on the serving engine state, the compiler infers the state operations from the \emph{data classes} (\S\ref{subsec:design-dsl}).
For example, when a program declares a \texttt{QWindow}, the compiler adds a \texttt{record} of the Q vectors into a buffer and a \texttt{read} of this buffer (\ding{202} in Figure~\ref{fig:snapkv-program}).
Similarly, when a computation reads the keys of the KVView, the compiler adds a \texttt{load} of the KV cache content (\texttt{C = load(kv)} in Figure~\ref{fig:snapkv-program}).

\mypara{Placement}
A \name program is written as a single Python function; however, its operations can happen in different stages of a request's lifecycle, as defined in \S\ref{subsec:bg-kvt}, so the compiler must decide the stage of each operation.
The principle of the placement is data dependency: an operation can only run after its inputs become available.

Once the \name compiler lowers the \name program into a program of fundamental operations only (\eg \ding{203} in Figure~\ref{fig:snapkv-program}, where the helper \texttt{attn\_mass} becomes a \texttt{score\_reduce} and a \texttt{reduce}), the compiler first finds the \emph{pinned} operations, \ie the operations that can run in only one stage because the data that they need exists only there.
For example, the \texttt{record} of the Q vectors is pinned to attend because the serving engine reads the Q vectors inside the attention and discards them.

The compiler then follows the computation graph forward from the pinned operations, and places each operation that depends on their outputs in the earliest stage where all of its inputs are available.
For example, in Figure~\ref{fig:snapkv-program}, the \texttt{score\_reduce} of SnapKV reads the recorded Q vectors of all layers, which are fully present only after the forward pass, so it is placed at post-forward; the \texttt{topk} then follows its input \texttt{A} to the same stage (\ding{204}).

The remaining operations do not depend on any pinned operation (\eg those that read the KV cache, which is available in every stage, such as the \texttt{load} and the \texttt{gather} in Figure~\ref{fig:snapkv-program}), so they could run in any stage.
The compiler places each of them in the stage of its earliest dependent, 
 \ie the earliest stage in which another operation reads its result, so that the result is produced where it is used and is not kept across stages.
If such an operation has no dependents, the compiler places it in the last stage, post-forward.

As a result, the compiler emits one \ir for each stage, \ie a sequence of computation and state operations that is independent of the serving engine.
For example, the SnapKV program in Figure~\ref{fig:snapkv-program} becomes two \irs (right): one that runs in attend, which records the Q vectors, and one that runs in post-forward, which reads them, computes the scores, and evicts tokens with~low~scores.

\tightsubsection{\name Runtime}%
\label{subsec:design-runtime}

Once a \name program is compiled into \irs, the \name runtime runs them inside the serving engine.
It consists of three parts: an {\em interface} with the serving engine, an {\em executor} that runs the \irs, and the {\em method~state~manager}.

\mypara{Engine interface}
To actually run an \ir, the \name runtime first needs an implementation of each operation in it for the serving engine.
Hence, the runtime exposes each of the computation operations (\S\ref{subsec:design-operations}) and the state operations (\S\ref{subsec:design-compilation}) (\eg all functions on the right of Figure~\ref{fig:snapkv-program} such as \texttt{record}) as an abstract method. An \emph{engine integration} implements these methods once for one serving engine, through its extension interfaces (\S\ref{sec:impl}); \name does not fix any implementation for them.\looseness=-1

The remaining question is when and where each \ir runs in the serving engine.
For this, the runtime provides one \emph{entry point} for each stage (\eg \texttt{KVCC.rt.attend()} and \texttt{KVCC.rt.post\_forward()} in Figure~\ref{fig:snapkv-program}). 
The engine integration calls each entry point from the extension interface of the module that acts at that stage (\eg the attention backend for the attend stage). 

\mypara{Executor}
When the engine integration calls an entry point, the executor walks the operations of that stage's \ir, resolves the arguments of each operation, and calls the engine integration's implementation of it.
For each request, the executor keeps a mapping from the virtual tokens the method keeps in KVView to the real token indices kept in the serving engine. 
The engine integration's implementation of the operations can then use these real indices to find the correct memory address in the KV cache pool.

\mypara{Method state manager}
Besides the serving engine state (\S\ref{subsec:design-compilation}), a \kvt also needs to keep its own auxiliary data between stages and steps, such as the recorded Q vectors, the scores that a method accumulates over steps, and the list of kept tokens.
We refer to such data as the \emph{method state}, and it is owned and managed by the \name runtime instead of the serving engine: the runtime carries it between the modules, so that the implementation of each operation manages no data of the methods.
The runtime allocates the buffers of the method state only once, before the serving engine sizes its KV cache pool, so that the serving engine takes them into account when it profiles the GPU memory; their sizes are decided by memory planning (\S\ref{subsec:design-data-optimization}).
When a \kvt evicts tokens, the runtime also reorders the method state (\eg the accumulated scores) accordingly, so that it stays aligned with the kept tokens.

\tightsubsection{Data management and optimization}%
\label{subsec:design-data-optimization}

A \kvt creates auxiliary data, and it also changes the KV cache content itself.
A strawman handles both in the simplest safe way. It reserves each buffer at a fixed worst-case size (\eg the model's context window limit). It only hides the evicted tokens from attention and keeps their KV blocks until the request ends, because the serving engine frees memory only as whole blocks. It also turns off the engine's prefix cache, because a changed KV cache can no longer be shared across requests.
However, this can cost more memory and more prefill computation than the \kvts are supposed to save.
To address these problems, \name applies three data-management optimizations, which all derive their decisions from the method's frontend implementation and require no change to the engine.

\mypara{Memory planning}
\name derives a minimum required size for each buffer from the \kvts' frontend implementation and configuration.
For example, for a method configured to keep $X$ tokens for each request, \name reserves space for only $X$ tokens, since at compile time it knows that \emph{at most} $X$ tokens are kept.
Moreover, \name does not store the attention scores of each new token, whose size grows with the length of the request. It stores only the Q vectors that the method requests (\eg those of the last 32 tokens for SnapKV) and the log-sum-exp of the attention logits of these tokens, whose sizes do not depend on the length of the request. It calculates the scores from them only when the method reads them, and frees the calculated scores right after this read, rather than keeping them until the request ends.\looseness=-1

\begin{figure}[t]
  \centering
  \includegraphics[width=\columnwidth]{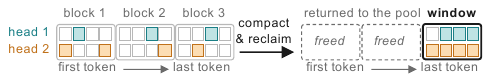}
  \vmintwenty
  \mycaption{fig:memory-reclamation}{Memory reclamation}{
  \name compacts the kept tokens of each head into one window at the end of the request's tokens, and returns the blocks before it to the pool.}
  \vmintwenty
\end{figure}

\mypara{Memory reclamation}
Some methods evict different tokens in each head and each layer, while the KV cache in a serving engine is typically managed at the block level, so a block cannot be freed unless the method evicts all of its tokens in all heads.
Hence, when a method evicts tokens, as Figure~\ref{fig:memory-reclamation} shows, \name moves and compacts the kept tokens of each head in each layer \emph{separately} into one window at the end of the request's blocks, whose length is determined by the head that keeps the most tokens.
After the compaction, only tokens kept inside the window are active and live tokens, so token slots before the window are freed and returned to the KV pool, available for other requests to use. 

\mypara{Prefix caching boundary}
An engine's prefix cache assumes that a cached token holds its unmodified keys and values, and that no request changes it once it is written to the KV cache pool.
A \kvt breaks both assumptions, and a modified KV cache often depends on the request: a token that is evicted for one request can be important for another request.
\name, therefore, derives one boundary for each method inside a request's tokens: tokens before the boundary keep the engine's normal cache identity, so other requests reuse them, and tokens after it are private to the request.
The boundary is determined from the method's frontend implementation, \ie which KV cache is request-specific, so that a request with a cache hit gives the same output as a request without one.

\tightsubsection{Execution optimization}%
\label{subsec:design-exec-optimization}

In our initial, naive implementation of the \name compiler and runtime, each method runs strictly as its frontend implementation is lowered.
We found that, in this form, the overhead of \kvts can outweigh their savings on KV cache I/O and computation.
The overhead comes from several sources: a kernel launch and a temporary result for each small operation, inefficient arithmetic, and values computed at every step but read only rarely.
For example, TOVA keeps only 1,536 tokens for each request, so 
the attention layers read far fewer keys than with the full KV cache, yet its mean inter-token latency is 59.3\,ms, higher than the 53.1\,ms of the full KV cache (Figure~\ref{fig:ablation-exec}).
To address this, \name applies four optimizations, three during compilation and one right before runtime.

\mypara{Operator fusion}
A method is a chain of small operations.
Run one by one, each operation launches a kernel and writes a temporary result, and the same work repeats for each layer and each request.
Instead, \name merges an operation into the operation that reads its result, and runs the same operation of all layers and all requests as one batch.
For example, for a method that scores each token and then keeps the top-$k$ tokens with the highest scores, \name fuses the two into one score-and-select operation, so the scores are never materialized in GPU memory.
A fused operation does not always require a specialized kernel. For instance, \name fuses the two forward passes of CacheBlend into one forward pass over both sets of tokens, which is the same forward call of the model on a larger input.

\mypara{Algebraic rewriting}
Executed as lowered, a method often does its arithmetic in the most expensive place: for each element of a key, or for each pair of keys.
\name applies a set of well-known algebraic laws (\eg distributivity) to rewrite such arithmetic into an equivalent form that requires less computation.
For example, a 4-bit quantization method stores each key $k$ as integer codes $c$ with one scale $s$ and one offset $z$ for each token, \ie $k = s \times c + z$.
Instead of restoring every key to full precision and then computing its dot product with the query $q$, \ie $q \cdot (s \times c + z)$, \name rewrites the arithmetic to compute the dot product on the codes and then apply the scale and the offset, \ie $s \times (q \cdot c) + z \times \sum_i q_i$.
Thus, the scale and the offset are applied once for each token rather than once for each element of each key, and the full-precision keys are never materialized.\looseness=-1

\mypara{Redundancy elimination}
Many \kvts modify the KV cache only every few steps to reduce the overhead.
Hence, \name analyzes the computation graph of the \irs and how the \kvts are configured, and prepares the schedule of each operation, which allows the executor to skip the operations whose output will not be read in this step.
For example, TOVA evicts tokens every $T$ steps based on the attention of the last step, so \name records the Q vectors and calculates the score only at the $T$th step, and skips both recording and scoring in the other $T - 1$ steps.

\mypara{Layout-driven kernel selection at model load time}
No single kernel is the fastest for every stored layout, model, and GPU.
For the same operation, the compiler lists the kernel candidates that fit the stored layout, and \name profiles them for a short moment while the model is loaded onto the GPUs, and keeps the fastest.

\tightsection{Implementation}%
\label{sec:impl}

With the assistance of coding agents, we implement a prototype of \name with two serving engine integrations, vLLM and SGLang.

\mypara{Engine integration}
\name reaches each serving engine only through its standard extension interfaces, \ie the plugin system of vLLM~\cite{vllmplugins}, and the plugin system and the hook registry of SGLang~\cite{sglanghooks}.
On vLLM, \name registers a custom attention backend, which calls the write and attend entry points (\S\ref{subsec:design-runtime}), and a KV connector, which calls the pre-prefill entry point before the LLM processes the context of a request and the post-forward entry point after each forward step.
On SGLang, \name adds an attention backend, which calls the attend entry point, a KV pool, whose write function calls the write entry point, and a hook around each forward step of the worker, which calls the pre-prefill entry point before the first forward step of a request and the post-forward entry point after each forward step.
Furthermore, the KV connector on vLLM and a prefix cache backend extension on SGLang implement the prefix caching boundary (\S\ref{subsec:design-data-optimization}).
Appendix~\ref{sec:appendix-data-classes} (Table~\ref{tab:appendix-state-op-interfaces}) maps each state operation to its module and its extension interface in both engines.

\mypara{CUDA graph support}
Both serving engines capture their decode forward step as a CUDA graph and replay it, where a replay runs the recorded kernels with the recorded arguments and memory addresses.
Breaking the CUDA graph, or forcing the serving engine to disable it, may cause a severe performance regression due to the kernel launch overhead.
To stay compatible, the write and attend programs of \name run inside the serving engine's CUDA graph, and their kernels only take arguments that depend on the shape of the batch.
The data that changes between steps (\eg the list of kept tokens of each request) lives in buffers that the runtime allocates only once at fixed addresses and rewrites before each step, so that a replay always reads the up-to-date data.
The post-forward programs, however, run outside the serving engine's CUDA graph.
Hence, for a batch shape that repeats, the runtime also captures them as a separate CUDA graph to reduce the kernel launch overhead of the post-forward programs themselves.\looseness=-1

\mypara{Code size}
The frontend, the compiler, and the executor of \name are about 3.1K, 4.2K, and 3.1K lines of Python, respectively, and the engine interface is only about 100 lines.
The implementation of the engine interface is about 2.7K lines for vLLM and about 2.2K lines for SGLang, and both build on about 3.8K lines that are shared across the two serving engines.
In addition, \name contains about 4.6K lines of custom Triton kernel code to support the fused operations (\eg scoring and selecting tokens in one operation), the attention over a different set of tokens for each head, and the attention over quantized keys and values.

\tightsection{Evaluation}%
\label{sec:eval}

\noindent The key takeaways from our evaluation are:
\begin{packeditemize}
  \item \name runs all 14 methods on unmodified engines, with 22--631$\times$ less code than hand-written integrations.
  \item \name matches or exceeds the system performance of all six hand-written integrations and of Vortex. 
  \item With \name's implementation, \kvts without prior hand-written integrations improve output generation throughput by up to 3.3$\times$. 
  \item Without \name's optimizations (\S\ref{subsec:eval-ablation}), a \kvt method can be even slower than the full KV cache; our optimizations cut the ITL by up to 4.7$\times$.
\end{packeditemize}

\tightsubsection{Evaluation Setup}%
\label{subsec:eval-setup}

\mypara{Models and hardware}
We use Qwen3-8B~\cite{qwen3}, a dense model with grouped-query attention, Qwen3.5-9B~\cite{qwen35}, a hybrid model with 8 attention layers and 24 linear-attention layers, and MiniMax-M2.7~\cite{minimaxm27}, a 230B-parameter mixture-of-experts (MoE) model. Following CacheBlend~\cite{cacheblend}, we use Mistral-7B-Instruct-v0.2~\cite{mistral7b} for non-prefix reuse.
All experiments run on NVIDIA H200 GPUs (141\,GB).

\begin{table*}[t]
  \centering
  \fontsize{8.5}{9.5}\selectfont
  \setlength{\tabcolsep}{4pt}
  \begin{tabular}{@{}l l c r r c r@{\,}l c c@{}}
    \toprule
    & & \multicolumn{3}{c}{Hand-written integration}
      & & \multicolumn{4}{c}{\name} \\
    \cmidrule(lr){3-5} \cmidrule(l){7-10}
    Method & Category & Engines Integration & \begin{tabular}[b]{@{}c@{}}Engine files changed\end{tabular} & LoC
      & & \multicolumn{2}{c}{LoC} & Engines Integration & \begin{tabular}[b]{@{}c@{}}Engine files changed\end{tabular} \\
    \midrule
    SnapKV & eviction & \textcolor{red}{\ding{55}} & --- & --- &  & 12 &  & vLLM, SGLang & 0 \\
    TOVA & eviction & \textcolor{red}{\ding{55}} & --- & --- &  & 8 &  & vLLM, SGLang & 0 \\
    Scissorhands & eviction & \textcolor{red}{\ding{55}} & --- & --- &  & 15 &  & vLLM, SGLang & 0 \\
    PyramidKV & eviction & \textcolor{red}{\ding{55}} & --- & --- &  & 14 &  & vLLM, SGLang & 0 \\
    ExpectedAttn. & eviction & \textcolor{red}{\ding{55}} & --- & --- &  & 30 &  & vLLM, SGLang & 0 \\
    KIVI & quantization & \textcolor{red}{\ding{55}} & --- & --- &  & 28 &  & vLLM, SGLang & 0 \\
    Quest & sparse attn. & \textcolor{red}{\ding{55}} & --- & --- &  & 24 &  & vLLM, SGLang & 0 \\
    \midrule
    TurboQuant & quantization & vLLM~\cite{turboquantvllm} & 11 & 3,713 &  & 17 & (218$\times$) & vLLM, SGLang & 0 \\
    SAW-INT4 & quantization & SGLang~\cite{sawint4code} & 7 & 2,848 &  & 19 & (150$\times$) & vLLM, SGLang & 0 \\
    QuaRot$^{\star}$ & quantization & vLLM~\cite{quarotvllm} & 6 & 922 &  & 23 & (40$\times$) & vLLM, SGLang & 0 \\
    R-KV & eviction & vLLM, SGLang~\cite{rkvcode} & 22 & 3,603 &  & 48 & (75$\times$) & vLLM, SGLang & 0 \\
    TriAttention$^{\ddagger}$ & eviction & vLLM~\cite{randomattentioncode} & 5$^{\dagger}$ & 8,838 &  & 14 & (631$\times$) & vLLM, SGLang & 0 \\
    RandomAttn & eviction & vLLM~\cite{randomattentioncode} & 5$^{\dagger}$ & 8,920$^{\S}$ &  & 19 & (469$\times$) & vLLM, SGLang & 0 \\
    CacheBlend & reuse & vLLM$^{\P}$~\cite{cacheblendcode} & 8 & 239 &  & 11 & (22$\times$) & vLLM, SGLang & 0 \\
    \midrule
    Total &  & 7 of 14 & 59 & 20,245 &  & 282 &  & 14 of 14 & 0 \\
    \bottomrule
  \end{tabular}
  \vminfive
  \mycaption{tab:method-compare}{Serving-engine integration of each method}{
  Seven of the 14 methods have no hand-written integration in vLLM or SGLang; \name serves all 14 on both engines with no engine source file change.
  $^{\dagger}$Monkeypatched at run time.
  $^{\star}$vLLM's INT4 per-token-head KV cache, which implements QuaRot's KV scheme.
  $^{\ddagger}$The authors' vLLM runtime with fixes from the Random Attention authors.
  $^{\P}$Offline research prototype, one request at a time.
  $^{\S}$TriAttention's runtime with a new selector, counted once in the total.
}
\vminten
\end{table*}

\mypara{Methods and budgets}
We evaluate 14 methods (Table~\ref{tab:method-compare}): SnapKV~\cite{snapkv}, TOVA~\cite{tova}, Scissorhands~\cite{scissorhands} and PyramidKV~\cite{pyramidkv} for long-context token eviction; TriAttention~\cite{triattention}, Random Attention~\cite{randomattention}, Expected Attention~\cite{expectedattention} and R-KV~\cite{rkv} for token eviction in long reasoning; QuaRot~\cite{quarot}, TurboQuant~\cite{turboquantvllm} and SAW-INT4~\cite{sawint4} at 4 bits and KIVI~\cite{kivi} at 2 bits for quantization; CacheBlend~\cite{cacheblend} for non-prefix reuse; and Quest~\cite{quest} for sparse attention at 1,024 tokens per KV head.
Each token eviction method runs at its \emph{near-lossless budget}, the smallest token budget whose accuracy is at least 97\% of the full KV cache, on LongBench~\cite{longbench} for the long-context methods and on MATH-500~\cite{hendrycks2021math,lightman2024verify} for the reasoning methods (Appendix~\ref{sec:appendix-budgets}).

\mypara{Serving workloads}
We serve real datasets with Poisson arrivals and sweep the rate in queries per second (QPS), following prior work~\cite{vllm,cacheblend,strata}.
\begin{packeditemize}
    \item \emph{LongBench}, which tests how many long prompts the KV pool keeps for prefix reuse: 128 prompts (randomly sampled from NarrativeQA, HotpotQA, TriviaQA and QMSum; 16,358 tokens on average), each sent four times, with reasoning off, temperature 0 and at most 1,024 output tokens, at 0.5--8 QPS.\looseness=-1
 \item \emph{MATH-500}, where output tokens grow to thousands: 500 problems (94 prompt tokens), with reasoning on, Qwen3's sampling and at most 31,000 output tokens, at 0.25--2 QPS.\looseness=-1
    \item \emph{MuSiQue}, for non-prefix reuse, following CacheBlend~\cite{cacheblend}: we split the contexts into 512-token chunks and pre-compute their KV caches; each of the 150 questions is served with the KV caches of its top-6 retrieved chunks.
\end{packeditemize}

\mypara{Baselines}
For a method with a \emph{hand-written integration} either merged or forked (Table~\ref{tab:method-compare}), we compare \name with that integration: upstream vLLM for TurboQuant and QuaRot, and the authors' forked serving engines for SAW-INT4, R-KV, TriAttention and Random Attention. CacheBlend's integration is an offline prototype that serves one request at a time, so we compare only its code size.
Each integration runs on the engine version that it supports, so we normalize both to the full KV cache on that version.
Sparse attention does not modify the KV cache, yet \name also extends to it: we add Quest to compare \name with Vortex~\cite{vortex,vortexcode}, an open-source state-of-the-art DSL and runtime built specifically for sparse attention, which runs on its own SGLang fork.
For the other methods, the baseline is vanilla vLLM and SGLang with the full BF16 KV cache and GPU prefix caching on.

\mypara{Metrics}
We report the total \emph{output tokens per second} for the end-to-end performance, the \emph{inter-token latency} (ITL), the mean time between two consecutive tokens, for the speed of each decode step, and the \emph{time to first token} (TTFT).

\begin{figure*}[t]
  \centering
  \includegraphics[width=0.95\linewidth]{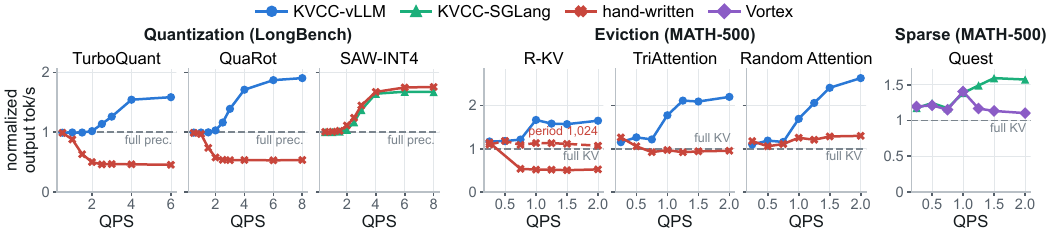}
  \vminten
  \mycaption{fig:native-baselines}{Comparison with hand-written integrations and Vortex}{
\name matches or exceeds the  throughput of every hand-written integration and of Vortex. Here we normalize the throughput to that of the full KV cache under the corresponding serving engine version, as hand-written integrations are pinned to a specific vLLM/SGLang version.  
  }
  \vminten
\end{figure*}

\tightsubsection{Engine Integration \& Development Effort}%
\label{subsec:eval-integration}

\begin{table}[t]
  \centering
  \fontsize{8}{10}\selectfont
  \setlength{\tabcolsep}{4pt}
  \begin{tabular}{@{}lrrl@{}}
    \toprule
    vLLM    & Engine lines & \name   & Reason for changes \\
    release & changed      & lines changed  & \\
    \midrule
    0.30 & --   & 0  & -- \\
    0.31 & 22K  & 4  & KV layout accessor moved \\
    0.32 & 98K  & 6  & block size moved; flag removed \\
    0.33 & 171K & 6  & -- \\
    0.34 & 253K & 10 & runner version flag removed \\
    \bottomrule
  \end{tabular}
  \vminfive
  \mycaption{tab:version-survival}{Maintenance effort across vLLM releases}{
  All changed lines (cumulative) are in \name's vLLM-specific code.}
  \vminten
\end{table}

\mypara{Development effort}
The seven hand-written integrations add 20,245 lines of code across 59 engine files in total (Table~\ref{tab:method-compare}).
With \name, each method is one function of at most 48 lines (Appendix~\ref{sec:appendix-programs}) built on \name's standard library (\S\ref{subsec:design-operations}), \ie 22--631$\times$ fewer lines than its hand-written integration, and no method changes any engine source file.

\mypara{Maintenance effort across engine versions}
We measure the \emph{maintenance effort} of \name as the number of lines that must change to keep it compatible on a new engine release.
Across five consecutive vLLM releases (0.30--0.34), the upstream churn is over 250K changed lines, yet \name needs at most 10 changed lines (Table~\ref{tab:version-survival}), and these changes are due to engine-side variable renames or removed arguments.
The \kvt programs, the compiler, and the executor do not need any changes.

\begin{figure*}[t]
  \centering
  \includegraphics[width=0.95\textwidth]{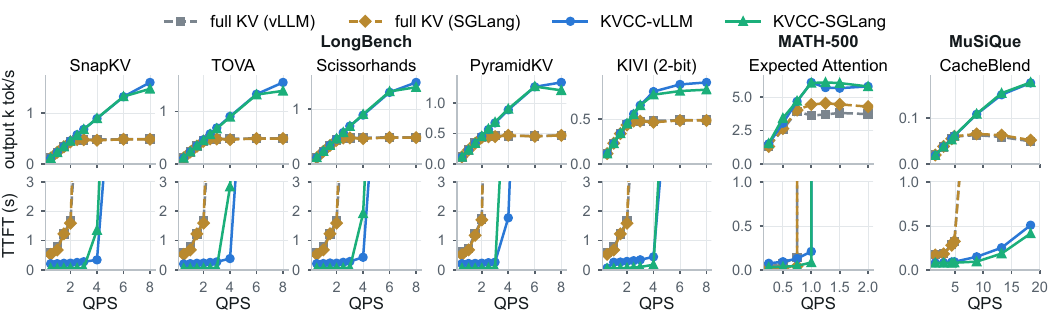}
  \vminten
  \mycaption{fig:e2e-real-datasets}{Methods without previous hand-written integrations run with \name on unmodified serving engines}{
  On \name, the six eviction and quantization methods raise the output throughput by up to 3.3$\times$ on LongBench and 1.7$\times$ on MATH-500, and hold 3--4$\times$ more requests compared to full KV cache on LongBench at a median TTFT of at most 1\,s.
  CacheBlend on Mistral-7B serves up to 3.6$\times$ the output throughput of recomputing every chunk.
  }
  \vminfive
\end{figure*}

\begin{figure*}[th]
  \centering
  \includegraphics[width=\textwidth]{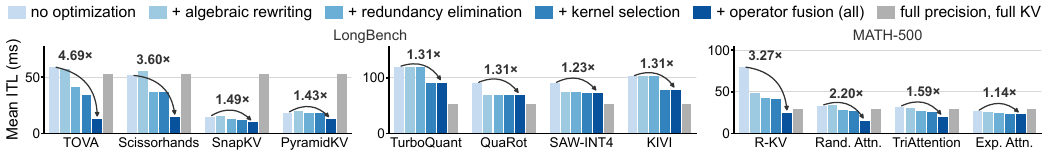}
  \vmintwenty
  \mycaption{fig:ablation-exec}{Execution ablation}{
  Mean ITL on vLLM once every request decodes at a concurrency of 128 requests on LongBench and 256 on MATH-500.
  }
  \vminten
\end{figure*}

\tightsubsection{Speed against Hand-written Integrations}%
\label{subsec:eval-hand-written-compare}

Figure~\ref{fig:native-baselines} normalizes each line to the full KV cache on the same engine, to eliminate the performance variance across engine versions.
On SAW-INT4, whose kernels and implementation are heavily tuned by its authors, \name matches its system performance. 
\name performs better than the other six: TurboQuant (0.46$\times$), vLLM's QuaRot KV cache (0.53$\times$), R-KV (0.50--0.52$\times$) and TriAttention (0.92--0.97$\times$) fall below the full KV cache, and Random Attention and Vortex's Quest reach only 1.21--1.30$\times$ and 1.10--1.17$\times$ higher output throughput than full KV cache. 
In contrast, \name achieves 1.49--2.63$\times$ higher throughput.

\mypara{Quantization}
With one request in flight, the vLLM upstream TurboQuant and QuaRot increase the decode computation latency by 2.7$\times$ and 1.8$\times$ respectively, compared to full KV cache, while on \name both take at most 1.17$\times$ longer decode computation.
This slower decode cancels out the capacity gain of quantization.
The slowdown of TurboQuant~\cite{turboquantblog, turboquantissue} is a known community issue with no fix.

\mypara{R-KV}
R-KV's forked serving engine by its authors suffers from a huge overhead in its important-token scoring process, taking up 73\% of its decode time, because it has to compare every pair of kept keys.
Evicting every 1,024 tokens helps to cut this cost (the dotted red line with ``period 1,024''), but the gain stays as low as 1.07--1.13$\times$ over full KV cache.

\mypara{TriAttention and Random Attention}
Both methods run on the same forked serving engine of vLLM; at 2 QPS, a step takes 61 and 53\,ms against 61\,ms for the full KV cache, while \name's implementation only takes 34 and 28\,ms against 66\,ms for full KV cache.
We believe there are three reasons.
First, their forked serving engine forces the engine into eager mode, which adds the kernel launch overhead that CUDA graphs avoid.
Second, TriAttention's scoring and selection add 36\% to each decode step.
Third, the runtime turns the prefix cache off, incurring many request preemptions, and thus significantly increases latency. 

\mypara{Quest}
From 1.25 QPS on, \name raises the output throughput by 1.49--1.59$\times$, while Vortex reaches only 1.10--1.17$\times$.
At this load, 12--17\% of Vortex's answers repeat until the 31,000-token limit, and its MATH-500 score drops from about 95 to 77--83, while \name stays at about 95.
We suspect that these long answers fill the KV pool: Vortex retracts requests 899--1,407 times and runs only 66--76 requests at a time, against about 104 on \name.

\tightsubsection{Methods with No Prior Integration}%
\label{subsec:eval-e2e}

Figure~\ref{fig:e2e-real-datasets} shows the six eviction and quantization methods without hand-written integrations (Table~\ref{tab:method-compare}), and CacheBlend.

\mypara{LongBench}
Token eviction raises the output throughput by up to 3.28$\times$ on vLLM and 3.05$\times$ on SGLang, and keeps the median TTFT below 0.3\,s at 3 QPS, where the full KV cache already waits 24\,s.
The gain comes from cache capacity: the 128 long-context prompts (2.1M tokens) do not fit the full KV pool in GPU memory (0.8M tokens), so the full KV cache reaches a cache hit rate of only 37\%, while the evicted cache of all prompts fits in the KV pool. 
Similarly, KIVI keeps many more prompts in the same pool for the same reason, and raises the throughput by up to 1.86$\times$ on vLLM and 1.71$\times$ on SGLang.
At a median TTFT of at most 1\,s, both serve 3--4 QPS, 3--4$\times$ the 1 QPS of the full KV cache.

\mypara{MATH-500}
Expected Attention raises the output throughput by up to 1.69$\times$ on vLLM and 1.36$\times$ on SGLang.
Specifically, on vLLM at 1 QPS, long output generation makes the full KV cache trigger preemption 11,490 times, while Expected Attention does not trigger preemption at all and its decode step only reads the kept tokens, reducing ITL from 61.4\,ms to 32.8\,ms.\looseness=-1

\mypara{Non-prefix reuse}
On \name, CacheBlend serves 3.6$\times$ and 3.4$\times$ the output throughput of recomputing every chunk on vLLM and SGLang, with a median TTFT of at most 0.51\,s at 18 QPS, while full recompute's TTFT has exploded to 8.7\,s, as CacheBlend recomputes only 15\% of the tokens.
Its F1 score stays within 3\% of recomputing on both engines.

\tightsubsection{Optimization Ablation Study}%
\label{subsec:eval-ablation}

\begin{figure}[t]
  \centering
  \includegraphics[width=\columnwidth]{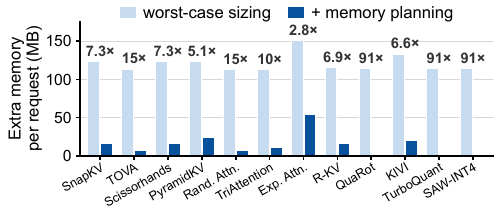}
  \vmintwenty
  \mycaption{fig:ablation-memory-planning}{Memory planning}{
  Memory planning cuts the extra memory that \name needs for each request by 2.8--91$\times$.}
  \vminten
\end{figure}

\mypara{Execution optimization}
We add the execution optimizations described in \S\ref{subsec:design-exec-optimization} one at a time on vLLM, with a closed loop at the engine's maximum concurrent running requests, so every bar has the same decode batch size (Figure~\ref{fig:ablation-exec}).
Without them, four of the eight eviction methods decode \emph{slower} than the full KV cache, because their operations run one by one for each layer and each request (\eg R-KV takes 80.0\,ms against 28.9\,ms for full KV cache).
Together, the optimizations cut the ITL by 1.14--4.69$\times$, and every eviction method decodes faster than the full KV cache with \name.
Each method gains from different optimizations: TOVA and Scissorhands mostly from redundancy elimination and operator fusion, R-KV from algebraic rewriting and operator fusion, QuaRot and SAW-INT4 from algebraic rewriting, and TurboQuant and KIVI from kernel selection.
The 4-bit methods still decode slower than BF16, as their codes must be dequantized before the attention kernel can use them; their end-to-end gain comes from the saved memory.

\mypara{Memory planning}
Memory planning cuts the extra memory of each concurrent request by 2.8--91$\times$, from 113--151\,MB to 1.3--54\,MB (Figure~\ref{fig:ablation-memory-planning}), because \name sizes the lists of kept tokens from the method's limit of kept tokens (1,536--4,608) instead of the maximum context (32,768 tokens).
For Random Attention with 256 running requests, the extra buffers shrink from 29\,GB to 1.9\,GB, which increases the fraction of the KV pool left for storing KV cache by 30\%. 

\tightsubsection{Other Model Architectures}%
\label{subsec:eval-models}

\begin{figure}[t]
  \centering
  \includegraphics[width=\columnwidth]{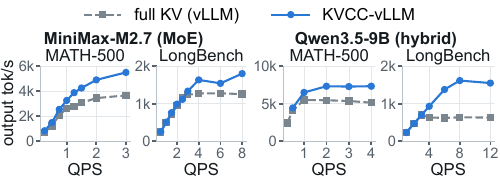}
  \vminten
  \mycaption{fig:models}{Other model architectures}{
  \name applied to an MoE model (MiniMax-M2.7) and a hybrid model (Qwen3.5-9B) improves output throughput by up to 1.5$\times$ and 2.5$\times$ respectively. 
  MATH-500 runs Random Attention and LongBench runs QuaRot.}
  \vminten
\end{figure}

\mypara{Large MoE model}
On MiniMax-M2.7, served by vLLM on four GPUs, Random Attention raises the output throughput by up to 1.50$\times$ on MATH-500, at a budget of 2,048 tokens, while keeping the accuracy drop within 2\%.
QuaRot raises output throughput by up to 1.44$\times$ on LongBench, and cuts the median TTFT at 4 QPS from 18.9\,s to 0.36\,s.
The gains are smaller than on Qwen3-8B, because four GPUs give less memory pressure, and the expert layers, which a \kvt does not optimize, dominate each decode step.\looseness=-1

\mypara{Hybrid model}
On Qwen3.5-9B, only 8 of the 32 layers keep a KV cache, and \name runs the same programs on these layers.
QuaRot raises the output throughput by up to 2.53$\times$ on LongBench, because its 4-bit KV pool keeps all prompts for reuse, while the full KV cache computes most prompts again.
Random Attention raises it by up to 1.43$\times$ on MATH-500.
This gain is smaller than on Qwen3-8B, because the long answers need a 4$\times$ larger budget (8,192 tokens) to stay near lossless, so eviction frees less memory.

\tightsection{Related Work}
\label{sec:related}

\mypara{\kvts}
Prior work shrinks the KV cache memory footprint~\cite{kvsurvey} by token eviction~\cite{h2o, scissorhands, tova, snapkv, pyramidkv, rkv, triattention, randomattention, expectedattention}, quantization~\cite{kivi, quarot, sawint4, turboquant}, and non-prefix reuse across requests~\cite{cacheblend, epic, promptcache}.
\name proposes no new method; it brings these \kvts to mainstream serving engines. 

\mypara{DSLs for sparse attention}
Vortex~\cite{vortex} is a DSL for \emph{sparse attention} (\eg Quest~\cite{quest}), which reduces the \emph{computation} of attention but not the \emph{size} of the KV cache.
Modifying the KV cache itself requires \name's placement and data management (\S\ref{sec:design-intro}).
\name also supports sparse attention, with performance comparable to Vortex (\S\ref{subsec:eval-hand-written-compare}).

\mypara{Modified serving engines}
Several systems modify a serving engine's memory manager, scheduler, or attention kernels, each for one method~\cite{diffkv, kvcompress} or one category of methods, such as token eviction~\cite{tangram, vtoken} or sparse attention~\cite{vortex, spin}.
They do not close the gap between research and production: each new \kvt or serving engine repeats the effort, and each modified serving engine stays at the version it was built on, while production still deploys the upstream serving engines, which keep evolving.
In contrast, \name runs \kvts of all categories as a plugin on unmodified vLLM and SGLang, through their commonly available extension interfaces.

\mypara{Heterogeneous KV cache management}
Jenga~\cite{jenga}, DiffKV~\cite{diffkv}, vTensor~\cite{vtensor}, and vToken~\cite{vtoken} manage a KV cache of non-uniform size or precision.
They are complementary to \name: each can serve as an optimization of a state operation (\eg \texttt{commit\_manifest}), which can be shared by all \kvts.

\mypara{Storage and tensor compilers}
Context caching systems~\cite{strata} decide where and when the KV cache is stored and loaded, which is orthogonal to \name.
\name borrows from tensor compilers~\cite{blelloch1990vector, futhark} the separation of \emph{what} to compute from \emph{how} to run it.

\tightsection{Discussion}
\vminfive
\label{sec:discussion}

\mypara{Why not coding agents}
Agents make integrations cheap, but coding was never the bottleneck (\S\ref{subsec:mot-pr}).
First, \emph{verifiability}: maintainers review a patch on the critical path (20,245 lines for seven hand-written ones), while a \name program has at most 48 lines.
Second, \emph{maintainability}: patches are re-validated for every method, engine, and release, whereas \name followed five vLLM releases with at most 10 changed lines (\S\ref{subsec:eval-integration}).
Third, \emph{performance}: four of the hand-written integrations fall below the full KV cache (\S\ref{subsec:eval-hand-written-compare}), while the compiler optimizes every method.
Agents can write \name programs, as they write Python, not assembly.

\mypara{Why inference-time optimizations}
Models increasingly shrink the KV cache at training time (\eg hybrid layers~\cite{qwen35} and latent attention~\cite{deepseekv2}), yet \name is still needed.
First, memory pressure depends on the workload, not only the architecture: on Qwen3.5-9B, where only 8 of 32 layers keep a KV cache, QuaRot on \name still raises throughput by up to 2.53$\times$ (\S\ref{subsec:eval-models}).
Second, some uses of the KV cache arise only at serving time, \eg non-prefix reuse of separately cached chunks~\cite{cacheblend, epic}:
CacheBlend on \name serves 3.6$\times$ the throughput of recomputing every chunk (\S\ref{subsec:eval-e2e}).

\tightsection{Conclusion}
\label{sec:conclusion}

We present \name, a complete system of DSL, compiler, and runtime that separates \kvts from LLM serving engines.
\name lets researchers write a \kvt once in PyTorch-like code and runs it efficiently inside unmodified serving engines.
We hope that \name narrows the gap between \kvt research and production.

\newpage
\bibliographystyle{plain}
\bibliography{reference}

\appendix
\onecolumn
\section{Details of the PR Study}%
\label{sec:appendix-pr}

This appendix gives the definitions, the methodology, the additional results, and the limitations of the PR study in \S\ref{subsec:mot-pr}.
Table~\ref{tab:pr-summary} summarizes the \kvt PRs.

\begin{table}[h]
\centering
\small
\setlength{\tabcolsep}{6pt}
\begin{tabular}{@{}lcccc@{}}
\hline
Engine & \# \kvt PRs & Merged & $\geq$3 core modules & Median LoC \\
\hline
vLLM   & 23 & 4 (17\%) & 12 (52\%) & 1{,}374 \\
SGLang & 27 & 4 (15\%) & 18 (67\%) & 925 \\
\hline
Total  & 50 & 8 (16\%) & 30 (60\%) & 1{,}018 \\
\hline
\end{tabular}
\caption{Few \kvt PRs are merged, and most of them change three or more core modules. The table covers the \kvt PRs opened in vLLM and SGLang between November 2024 and May 2026.}
\label{tab:pr-summary}
\end{table}

\mypara{Definitions}
A \emph{\kvt PR} is a PR that adds a new \kvt, or a new KV cache format, to the serving engine.
We do not count PRs that only fix, test, document, or port an existing \kvt to another backend (\eg FP8 KV cache, which both engines supported before our study), nor \emph{model-native} sparsity or compression, \ie sparsity or compression that the model is trained with, so the engine must implement it to serve the model correctly.
A \emph{core module} is a software component of the serving engine that every request passes through, such as the scheduler, the KV cache manager, the attention backends, the model runner, and the GPU kernels.
The \emph{intrusiveness} of a PR is the number of unique core modules that it changes, together with the LoC that it adds and deletes.

\mypara{Collecting \kvt PRs}
We search the titles and descriptions of the 42{,}454 PRs opened in vLLM and SGLang between November 2024 and May 2026 for 65 keywords and method names in four groups, \ie the three categories of \kvts (with low-rank compression under quantization) and sparse attention:
\begin{itemize}
\item \emph{Quantization and compression}: ``KV cache quantization'', ``quantized KV'', ``KV quantization'', ``KV cache compression'', ``KV compression'', ``compress KV'', ``compressed KV'', ``kv-cache-dtype'' (in three spellings), ``FP8 KV'', ``INT8 KV'', ``low-rank KV'', TurboQuant, KIVI, KVQuant, GEAR, ZipCache, Palu, SQuat, KVarN, xKV, and Lexico.
\item \emph{Token eviction}: ``token eviction'', ``KV eviction'', ``token dropping'', ``token pruning'', ``KV pruning'', ``KV cache pruning'', ``evict tokens'', ``drop tokens'', ``heavy hitter'', ``attention sink'', ``token merging'', ``KV merging'', ``dynamic memory compression'', H2O, SnapKV, PyramidKV, StreamingLLM, Scissorhands, FastGen, TOVA, Keyformer, KVzip, R-KV, and ChunkKV.
\item \emph{Sparse attention}: ``sparse attention'', ``top-k attention'', ``sparse KV'', ``attention sparsity'', MInference, and Quest.
\item \emph{Non-prefix KV cache reuse}: ``non-prefix'', ``KV cache sharing'', ``KV cache blending'', ``KV cache transformation'', ``KV cache editing'', ``selective recompute'', CacheBlend, CacheGen, DroidSpeak, TurboRAG, KVLink, and EPIC.
\end{itemize}
We issue one query per keyword per engine and keep only exact matches, which returns 1{,}281 PRs (802 from vLLM and 479 from SGLang).
We then filter these PRs in two steps.
First, we drop the PRs whose only match is the \texttt{--kv-cache-dtype} flag, most of which merely paste a benchmark command in their description; 712 PRs remain.
Second, we manually classify the 712 PRs by their titles into four groups: 61 PRs that add a new method, 231 follow-ups to an existing KV cache quantization (\ie fixes, ports to new backends, tests, and documentation), 115 PRs on model-native sparsity or compression, and 305 PRs that only mention a keyword.
Of the 61 PRs, we leave out the 11 that implement sparse attention, which leaves the 50 \kvt PRs that we study. 

\mypara{Core modules}
A file is \emph{core} if its directory path contains one of a fixed list of keywords (\eg \texttt{core}, \texttt{engine}, \texttt{worker}, \texttt{scheduler}, \texttt{attention}, \texttt{kv\_cache}, \texttt{mem\_cache}, \texttt{distributed}, \texttt{kernel}, and \texttt{compilation}) and none of its path components is an excluded directory, \ie tests, documentation, examples, benchmarks, model definitions, and separate sub-packages (\eg \texttt{sgl-router}).
A \emph{core module} is the directory of a core file, truncated to three levels (\eg \texttt{vllm/v1/core} and \texttt{srt/mem\_cache}).
We match keywords instead of fixed paths so that the rule stays valid across refactors; for example, the migration of vLLM from its V0 to its V1 engine moved many files.
The full keyword list is available in our artifact.

\mypara{The general cohort}
The \emph{general cohort} consists of the PRs that are opened by external contributors and change at least one core module.
We consider the author of a PR \emph{external} if the author had never held push access to the repository when the PR was opened.
We determine this at the time of each PR, rather than from the author's current status, since the current status reveals whether the author's PRs were merged later.
To make sure that the outcome of each PR has settled, we only include the PRs opened at least 60 days before our data collection (\ie before March 22, 2026), and we exclude the PRs that change only tests or only documentation.

\mypara{Measurements}
We count a review or a comment as coming from a \emph{maintainer} only if its author is a member, collaborator, or owner of the repository.
Thus, automated review bots and comments from other external contributors do not count.
The LoC of a PR is the number of added lines plus the number of deleted lines reported by GitHub.

\mypara{Classifying why PRs are not merged}
To understand why intrusive PRs are not merged, we take the 233 PRs in the general cohort that change at least 500 LoC in two or more core modules, come from first-time contributors, and received a review or a comment from a maintainer, yet were not merged.
We give the full conversation of each PR to an LLM with a fixed prompt, which assigns the main reason that the PR was not merged; a second, stronger LLM re-classifies the PRs that the first one marks as ambiguous.
The prompts are available in our artifact.

\mypara{Additional results}
\emph{Repeated attempts.} 36 of the 50 \kvt PRs are repeated attempts at three quantization schemes: 14 try to add INT8 or INT4 KV cache, 11 try to add FP4 KV cache, and 11 try to add TurboQuant~\cite{turboquant}.
Even for TurboQuant, only one of the 11 PRs is merged; this PR changes 2{,}966 LoC in 6 core modules of vLLM.

\emph{Intrusive PRs are less likely to be merged.} Since 50 PRs are too few to relate intrusiveness to the merge rate, we use the 8{,}651 PRs of the general cohort (5{,}754 from vLLM and 2{,}897 from SGLang).
The merge rate drops from 54\% (vLLM) and 49\% (SGLang) for PRs that change one core module to 35\% and 28\% for those that change three or more, while the fraction of PRs that \emph{never} receive a review or a comment from a maintainer grows from 24\% and 31\% to 35\% and 40\%.
When a PR that changes three or more core modules also changes at least 1{,}000 LoC and comes from a first-time contributor, only 9\% (vLLM) and 11\% (SGLang) are merged.

\emph{Why intrusive PRs are not merged.} Among the 233 PRs classified above, the most common reason is that the contributor stops responding to a review, a rebase request, or a failing test (38\% in vLLM and 55\% in SGLang), followed by the PR being superseded by another PR that does the same thing (26\% and 11\%).
Only 15\% and 10\% of the PRs get explicit pushback from maintainers on their design.

\mypara{Limitations}
Our keyword search may miss \kvt PRs that neither name a method nor use any of our keywords, and classifying PRs by their titles may mislabel some of them.
Moreover, a PR that is not merged is not necessarily rejected: it may be superseded by another PR or withdrawn by its author.
Finally, we study only two serving engines, and the relation between intrusiveness and the merge rate in the general cohort is a correlation; we do not claim that intrusiveness is the only reason that a PR is not merged.

\section{Near-lossless Budgets}%
\label{sec:appendix-budgets}

Table~\ref{tab:budgets} lists the near-lossless budget of each token eviction method on Qwen3-8B (\S\ref{subsec:eval-setup}).

\begin{table}[ht]
  \centering
  \fontsize{8.5}{10}\selectfont
  \begin{tabular}{llrrr}
    \toprule
    Method & Dataset & Budget (tok) & Score & Drop (\%) \\
    \midrule
    Full KV           & LongBench & --     & 50.51  & --    \\
    SnapKV            & LongBench & 1,024  & 49.19  & 2.6   \\
    TOVA              & LongBench & 1,536  & 49.42  & 2.2   \\
    Scissorhands      & LongBench & 1,536  & 49.35  & 2.3   \\
    PyramidKV         & LongBench & 1,536  & 49.54  & 1.9   \\
    \midrule
    Full KV           & MATH-500  & --     & 96.60  & --    \\
    RandAttn.  & MATH-500  & 2,048  & 94.40  & 2.3   \\
    TriAttention.      & MATH-500  & 3072   & 94.20  & 2.5  \\
    ExpectedAttn. & MATH-500  & 4,096  & 94.00  & 2.7   \\
    R-KV              & MATH-500  & 4,096  & 94.80  & 1.9   \\
    \bottomrule
  \end{tabular}
  \vminten
  \mycaption{tab:budgets}{Near-lossless budgets}{
  The near-lossless budget of each token eviction method on Qwen3-8B, its score (the LongBench average over four tasks, or the MATH-500 accuracy in \%) and its drop from the full KV cache, relative to the score of the full KV cache.}
\end{table}

\section{Placement Algorithm}%
\label{sec:appendix-placement}

Listing~\ref{lst:placement} gives the placement walk of the \name compiler (\S\ref{subsec:design-compilation}).
The input is the lowered program, a list of fundamental operations in dependency order.
The output is the stage of each operation.
For brevity, the listing omits the helper functions for sparse attention (Table~\ref{tab:appendix-sparse-helpers}), which are bound to the attend stage.

\begin{lstlisting}[style=mystyle, language=Python, label={lst:placement},
  caption={The placement walk of the \name compiler.}]
STAGES = [pre_prefill, write, attend, post_forward]  # in running order
COMMIT = [pre_prefill, post_forward]  # stages that commit a manifest

def place(program):
    stage = {}

    # Pass 1: stage-bound operations (the anchor points)
    for op in program:
        s = pinned_stage(op)
        if s is not None:
            stage[op] = s

    # Pass 2: as soon as the inputs are available
    for op in program:
        if op in stage:
            continue
        placed = [stage[i] for i in inputs(op) if i in stage]
        if makes_view(op):         # a view is resolved where it is read
            placed = [s for s in placed if s != write]
        if not placed:
            continue               # no input fixes a stage: pass 3
        s = latest(placed)
        if reaches_returned_view(op):
            s = first(c for c in COMMIT if c >= s)
        stage[op] = s

    # Pass 3: on demand, from the last operation to the first
    for op in reversed(program):
        if op in stage:
            continue
        used = [stage[r] for r in readers(op) if r in stage]
        if not used:
            stage[op] = post_forward
        elif earliest(used) == attend and period_value(op):
            stage[op] = post_forward    # compute once, not in each step
        else:
            stage[op] = earliest(used)

    return stage

def pinned_stage(op):
    if op is match:                    # reusable KV cache
        return pre_prefill
    if op is read or (op is score_reduce and reads_queries(op)):
        return post_forward
    if op is map and encodes_new_tokens(op):
        return write if covers_all_tokens(op) else post_forward
    if op is topk and selects_kept_tokens(op):
        return post_forward
    return None
\end{lstlisting}

\mypara{Stage-bound operations}
\texttt{pinned\_stage} covers four cases.
The \texttt{match} of reusable KV cache runs at pre-prefill, before the model runs.
The \texttt{read} of the recorded Q vectors, and a \texttt{score\_reduce} over them, run at post-forward, because the Q vectors of all layers of a step exist only after its forward pass.
A \texttt{map} that the program marks to encode new tokens runs at write when it covers all tokens; when it covers only a range of tokens, it runs at post-forward.
A \texttt{topk} that selects the tokens to keep runs at post-forward.

\mypara{Conditions}
\texttt{makes\_view} is true for an operation whose results are all views and that does not rewrite stored values.
\texttt{reaches\_returned\_view} is true when the view that an operation produces reaches the KVView that the program returns through view operations only; an operation that only rewrites stored values (a value transform, \texttt{forward}, or \texttt{scatter\_reduce}) never satisfies it.
\texttt{period\_value} is true when an operation produces a value that is not a view and that does not change at each step.
\section{Operations and Data Classes}%
\label{sec:appendix-data-classes}

This appendix lists the data classes, the fundamental operations of both types (computation and state), the reducers and the standard library of \name (\S\ref{subsec:design-kv-view}, \S\ref{subsec:design-operations}).
Every data class is lazy: a \name program builds a description of the computation, and no data moves until the runtime executes the \irs.

\mypara{Data classes}
Table~\ref{tab:appendix-data-classes} lists the data classes that a \name program handles.
A program receives one \texttt{KVView} and returns one \texttt{KVView}; the other classes carry what the program reads or computes on the way.

\begin{table}[h!]
  \centering
  \fontsize{8.5}{10}\selectfont
  \begin{tabular}{@{}lp{5.6in}@{}}
    \toprule
    Data class & Meaning \\
    \midrule
    \texttt{KVView} & The KV cache of one request as one contiguous tensor over layer, head, token and channel. \texttt{kv.tok} addresses its token dimension, and \texttt{kv.k} and \texttt{kv.v} address its keys and its values. The view also reports its shape (\texttt{tokens}, \texttt{layers}, \texttt{heads}, \texttt{channels}), its position in the model (\texttt{layer\_index}, \texttt{head\_index}) and its stored type (\texttt{dtype}). \\
    \texttt{QWindow} & The Q vectors of the last $W$ tokens, from \texttt{kv.queries(window=W)}. Only a map or a reduction can read it. \\
    \texttt{Evidence} & The result of a reduction, for example one score for each token. It records its dimensions and its lifetime (one step, one request, or the whole program). \\
    \texttt{Selection} & A set of positions along one dimension (token or channel), for example a range or the result of \texttt{topk}. It is a description, not an index array. \\
    \texttt{Param} & A value that the serving engine supplies, for example a constant, a rotation matrix or a codebook. The program declares its kind, its shape in dimension names, and its lifetime. \\
    \texttt{Scalar} & An integer of one request as a symbolic formula, for example the token count or a budget for each layer. \\
    \texttt{Cond} & A comparison of two \texttt{Scalar} values. Only \texttt{where} can read it. \\
    \texttt{Share}, \texttt{Shares} & A size as a fraction of the prompt length, with the rounding rule of the method's reference code, and a sum of such sizes. \\
    \texttt{Reducer} & A registered reducer: an identity, a lift function, a merge function and an optional finalize function (Table~\ref{tab:appendix-reducers}). \\
    \texttt{Transform} & A registered value transform: an encode function, a decode function and the stored type (for example \texttt{quantize}). \\
    \bottomrule
  \end{tabular}
  \mycaption{tab:appendix-data-classes}{Data classes}{
  The data classes of a \name program.}
\end{table}

\mypara{Computation operations}
Table~\ref{tab:appendix-core-ops} lists the computation operations.
Together with the state operations below, they form the fundamental operations of \name. The compiler sees only the fundamental operations: each helper of the standard library lowers to a composition of them.

\begin{table}[h!]
  \centering
  \fontsize{8.5}{10}\selectfont
  \begin{tabular}{@{}llp{4.7in}@{}}
    \toprule
    Class & Operation & Meaning \\
    \midrule
    Map & \texttt{map} & Applies one function to each element, or to each aligned group of elements of several inputs. \\
    \midrule
    Reduction & \texttt{reduce} & Joins the elements along the named dimensions with a reducer. With a window, it pools along the dimension and keeps it. With a group size, it gives one result for each group. \\
    & \texttt{scatter\_reduce} & Folds the elements of a source view into the destination elements at the selected positions. The mode says how a source element joins the destination element (replace, or a weighted merge). \\
    \midrule
    Indexing & \texttt{gather} & Keeps the elements at the selected positions along one dimension (token or channel). \\
    & \texttt{cat} & Concatenates views along the token dimension. The positions must keep increasing. \\
    & \texttt{topk} & Returns the positions of the $k$ largest elements along one or more dimensions, with an optional fallback when the domain is too small. \\
    \midrule
    Standalone & \texttt{score\_reduce} & Applies a pair function to each (query, key) pair or (key, key) pair and joins the results with a reducer. The default pair function gives the attention scores. \\
    & \texttt{forward} & Recomputes the selected tokens through the model with the serving engine's model forward. \\
    \bottomrule
  \end{tabular}
  \mycaption{tab:appendix-core-ops}{Computation operations}{
  The eight computation operations of \name.}
\end{table}

\mypara{State operations}
Table~\ref{tab:appendix-state-ops} lists the state operations.
A \name program does not call them.
The compiler infers them from the program (\S\ref{subsec:design-compilation}), and an engine integration implements them once for each serving engine (Table~\ref{tab:appendix-state-op-interfaces}).

\begin{table}[h!]
  \centering
  \fontsize{8.5}{10}\selectfont
  \begin{tabular}{@{}llp{4.7in}@{}}
    \toprule
    Engine state & Operation & Meaning \\
    \midrule
    KV cache & \texttt{load} & Reads the stored keys and values of the selected tokens as tensors. \\
    & \texttt{store} & Writes keys and values to the KV cache, for example the quantized ones. \\
    \midrule
    Manifest & \texttt{read\_manifest} & Reads the current manifest of the request: the live tokens, their positions and the stored layout for each layer and head. It is the first operation of each run. \\
    & \texttt{commit\_manifest} & Publishes the new manifest that the program decided, for example the tokens that stay. The engine then updates its block table and frees the blocks of the evicted tokens. \\
    \midrule
    Q vectors & \texttt{record} & Keeps the Q vectors of the last $W$ tokens during the model forward. \\
    & \texttt{read} & Reads the kept Q vectors for a map or a reduction. \\
    \midrule
    Stored KV caches & \texttt{match} & Gives the stored KV spans that cover the tokens of the request, in order, as a \texttt{KVView}. \\
    \bottomrule
  \end{tabular}
  \mycaption{tab:appendix-state-ops}{State operations}{
  The state operations that the compiler adds to a \name program, one or two for each kind of engine state.}
\end{table}

\mypara{State operations and extension interfaces}
Table~\ref{tab:appendix-state-op-interfaces} lists, for each state operation, the module that holds its data in each serving engine, and the extension interface of this module that can carry the operation.
The module that holds a kind of state differs between the two serving engines, but in each serving engine one module, and thus one extension interface, is enough for each state operation.
For convenience, our prototype reaches a second interface in a few places, \eg \texttt{load} on vLLM takes the block table from the attention backend, although the KV connector already receives the block IDs of each request.

\begin{table}[h!]
  \centering
  \fontsize{8.5}{10}\selectfont
  \begin{tabular}{@{}l ll ll@{}}
    \toprule
    & \multicolumn{2}{c}{vLLM} & \multicolumn{2}{c}{SGLang} \\
    \cmidrule(lr){2-3} \cmidrule(l){4-5}
    Operation & Module & Extension interface & Module & Extension interface \\
    \midrule
    \texttt{load} & KV cache & KV connector & model worker & hook registry \\
    \texttt{store} & KV cache & KV connector & KV pool & KV pool class of the platform plugin \\
    \midrule
    \texttt{read\_manifest} & scheduler & KV connector & model worker & hook registry \\
    \texttt{commit\_manifest} & KV cache manager & KV connector & prefix cache & prefix cache registry \\
    \midrule
    \texttt{record} & attention backend & attention backend registry & attention backend & attention backend registry \\
    \texttt{read} & ---$^{\dagger}$ & KV connector & ---$^{\dagger}$ & hook registry \\
    \midrule
    \texttt{match} & scheduler & KV connector & prefix cache & prefix cache registry \\
    \bottomrule
  \end{tabular}
  \mycaption{tab:appendix-state-op-interfaces}{State operations and extension interfaces}{
  The module that holds the data of each state operation, and the extension interface of this module that can carry the operation, in vLLM and in SGLang.
  On SGLang, the model worker reaches the KV pool and the token table of each request through its model runner.
  $^{\dagger}$\texttt{read} reads the buffer that \texttt{record} filled, which \name owns, so it needs no data of the serving engine.}
\end{table}

\mypara{Reducers}
Table~\ref{tab:appendix-reducers} lists the reducers that \texttt{reduce} and \texttt{score\_reduce} take by name.
Each reducer is a commutative monoid, which \name checks at registration, so the runtime can reduce chunks in any order and merge the partial results.

\begin{table}[h!]
  \centering
  \fontsize{8.5}{10}\selectfont
  \begin{tabular}{@{}lp{5.2in}@{}}
    \toprule
    Reducer & Result \\
    \midrule
    \texttt{sum}, \texttt{mean}, \texttt{max}, \texttt{min} & The sum, the mean, the largest and the smallest element. \\
    \texttt{count} & The number of elements that pass a predicate (the nonzero elements by default). \\
    \texttt{absmax}, \texttt{abs\_sum} & The largest magnitude and the sum of the magnitudes. \\
    \texttt{l2}, \texttt{rms} & The Euclidean norm and the root mean square. \\
    \texttt{range} & The difference max $-$ min. \\
    \texttt{logsumexp} & The logarithm of the sum of the exponentials. \\
    \texttt{first}, \texttt{last} & The smallest and the largest index whose element passes a predicate, with its value. \\
    \texttt{gaussian\_log\_mean} & The logarithm of the mean of $e^{x}$ when $x$ is Gaussian, from the mean and the variance of the elements. \\
    \bottomrule
  \end{tabular}
  \mycaption{tab:appendix-reducers}{Reducers}{
  The built-in reducers. Users register new reducers with \texttt{ops.reducer}.}
\end{table}

\mypara{Standard library}
Table~\ref{tab:appendix-stdlib} lists the helper functions of the standard library.
Each helper is a composition of the fundamental operations in the third column, and it registers through the same public registry that users have.

\begin{table}[h!]
  \centering
  \fontsize{8}{9.2}\selectfont
  \begin{tabular}{@{}l>{\raggedright\arraybackslash}p{1.35in}>{\raggedright\arraybackslash}p{1.2in}p{3.0in}@{}}
    \toprule
    On & Helper & Built from & Meaning \\
    \midrule
    \texttt{KVView} & \texttt{tok[a:b]}, \texttt{tok.gather} & \texttt{gather} & Keeps a token range, or the tokens of a \texttt{Selection}. \\
    & \texttt{tok.map} & \texttt{map} & Computes one score for each token from its coordinates (layer, head, position). \\
    & \texttt{cat} & \texttt{cat} & Concatenates this view with other views. \\
    & \texttt{sink\_window} & \texttt{gather}, \texttt{cat} & Gives the first $s$ tokens and the last $w$ tokens. \\
    & \texttt{prune\_channels} & \texttt{gather} & Stores only the selected channels. \\
    & \texttt{cast}, \texttt{scale}, \texttt{shift} & \texttt{map} & Stores K and V in another type, multiplied by a factor, or minus an offset. \\
    & \texttt{quantize} & \texttt{map} & Stores K and V as a low-bit type with a scale for each side. \\
    & \texttt{rotate} & \texttt{map} & Rotates the stored K, V or both by an orthogonal matrix. \\
    & \texttt{vq} & \texttt{map} & Stores one codebook index for each value, with nearest or stochastic rounding. \\
    & \texttt{encode\_as} & \texttt{map} & Stores K and V in a registered record format. \\
    & \texttt{queries} & \texttt{record}, \texttt{read} & Gives the \texttt{QWindow} of the last $W$ tokens. \\
    & \texttt{reuse\_cached} & \texttt{match}, \texttt{forward}, \texttt{map}, \texttt{scatter\_reduce} & Builds the view from cached KV spans and computes the tokens that no span covers. \\
    & \texttt{refresh} & \texttt{forward}, \texttt{scatter\_reduce} & Recomputes the selected tokens and writes them in place. \\
    & \texttt{seams} & (none) & Gives the first token of each reused span as a \texttt{Selection}. \\
    & \texttt{probe\_deviation} & \texttt{forward}, \texttt{map}, \texttt{reduce}, \texttt{scatter\_reduce} & Scores how far each reused token is from its recomputed value in the first layers. \\
    & \texttt{probe\_mass} & \texttt{forward}, \texttt{reduce} & Scores each token by the attention that it gets when the model reconstructs the prompt. \\
    \midrule
    \texttt{kv.k}, \texttt{kv.v} & \texttt{map} & \texttt{map} & Applies a function to the keys (or the values) only. \\
    & \texttt{reduce} & \texttt{reduce} & Reduces the keys (or the values) along the token or the channel dimension. \\
    & \texttt{unit} & \texttt{map} & Divides each vector by its norm. \\
    & \texttt{norm} & \texttt{reduce} & Gives the norm of each channel over the tokens. \\
    & \texttt{amax} & \texttt{reduce} & Gives the largest magnitude as a \texttt{Param}, for example as a quantization scale. \\
    & \texttt{statistic} & \texttt{reduce} & Gives one statistic for each token or each token group, which the runtime stores next to the record. \\
    & \texttt{score\_reduce} & \texttt{score\_reduce} & Scores this side of one view against one side of another view. \\
    & \texttt{pairwise\_cos} & \texttt{map}, \texttt{score\_reduce} & Reduces the cosine similarity of each pair of tokens. \\
    \midrule
    \texttt{QWindow} & \texttt{attn\_mass} & \texttt{score\_reduce}, \texttt{reduce}, \texttt{map} & Gives the attention that each stored token gets from the Q vectors of the window, with optional smoothing and decay. \\
    & \texttt{score\_reduce} & \texttt{score\_reduce} & Scores the Q vectors against one side of a view with a custom pair function. \\
    & \texttt{map} & \texttt{map} & Applies a function to the Q vectors. \\
    & \texttt{norm} & \texttt{reduce} & Gives the norm of each Q vector channel over the window. \\
    & \texttt{ahead} & \texttt{map} & Moves each Q vector to the mean of the next positions. \\
    \midrule
    \texttt{Evidence} & \texttt{topk} & \texttt{topk} & Selects the $k$ best tokens of a domain. \\
    & \texttt{topk\_frac} & \texttt{map}, \texttt{topk} & Selects the best fraction of the elements. \\
    & \texttt{reduce} & \texttt{reduce} & Reduces along one dimension. \\
    & \texttt{smooth} & \texttt{reduce} & Pools along the token dimension with a sliding window. \\
    & \texttt{softmax}, \texttt{zscore} & \texttt{reduce}, \texttt{map} & Normalizes along one dimension. \\
    & \texttt{log}, \texttt{blend}, \texttt{+ - * /} & \texttt{map} & Pointwise arithmetic on one or two \texttt{Evidence} values or a scalar. \\
    \midrule
    \texttt{Param} & \texttt{freeze} & (none) & Computes the value one time for each request and then reuses it. \\
    & \texttt{ahead} & \texttt{map} & Moves a calibrated Q vector to the next positions of the request. \\
    \midrule
    \texttt{Selection} & \texttt{sel.window} & (none) & Builds a fixed-width window after each start position. \\
    \midrule
    \texttt{Scalar} & \texttt{+ - * //}, comparisons & (none) & Symbolic integer arithmetic. A comparison gives a \texttt{Cond}. \\
    & \texttt{smin}, \texttt{smax}, \texttt{cdiv}, \texttt{where} & (none) & The minimum, the maximum, the ceiling division, and a choice of two values by a \texttt{Cond}. \\
    & \texttt{table\_value} & (none) & Reads a constant table, for example one value for each layer and head. \\
    \midrule
    Function bodies & \texttt{dot}, \texttt{norm}, \texttt{cos}, \texttt{unit}, \texttt{pair\_norm} & (none) & Pointwise helpers for the function that a \texttt{map} or a \texttt{score\_reduce} takes. \\
    \bottomrule
  \end{tabular}
  \mycaption{tab:appendix-stdlib}{Standard library}{
  The helper functions of the standard library, by the data class that they are called on, and the fundamental operations that each helper lowers to. Helpers marked (none) are symbolic and add no operation to the program.}
\end{table}

\mypara{Helper functions for sparse attention}
Sparse attention does not modify the KV cache: it only limits the tokens that the attention reads at each step.
Table~\ref{tab:appendix-sparse-helpers} lists the helper functions for it, which the Quest program uses (Appendix~\ref{sec:appendix-programs}).
These helpers are built from the same computation operations as the other helpers.
They differ in two points: they read the Q vectors of the current step, so they are bound to the attend stage, and the selected view is not committed to the manifest, so the stored KV cache does not change.
As for \texttt{forward} and \texttt{score\_reduce}, our prototype does not split \texttt{against} and \texttt{attend\_select} into these operations: it keeps each of them as one attend-stage operation with its own kernel.

\begin{table}[h!]
  \centering
  \fontsize{8}{9.2}\selectfont
  \begin{tabular}{@{}l>{\raggedright\arraybackslash}p{1.35in}>{\raggedright\arraybackslash}p{1.2in}p{3.0in}@{}}
    \toprule
    On & Helper & Built from & Meaning \\
    \midrule
    \texttt{kv.k} & \texttt{extrema} & \texttt{reduce} & Gives the minimum and the maximum of each key channel over each group of tokens. \\
    \midrule
    \texttt{QWindow} & \texttt{against} & \texttt{score\_reduce}, \texttt{reduce}, \texttt{topk} & Scores each token group against the Q vectors of the current step, from the statistics of the group, and selects the groups with the highest scores. \\
    \midrule
    \texttt{KVView} & \texttt{attend\_select} & \texttt{gather} & Makes the attention read only the tokens of a \texttt{Selection}, plus an optional \texttt{Selection} that it always reads. \\
    \midrule
    \texttt{Selection} & \texttt{sel.arange}, \texttt{sel.cat} & (none) & Builds a range of positions, and concatenates selections. \\
    \bottomrule
  \end{tabular}
  \mycaption{tab:appendix-sparse-helpers}{Helper functions for sparse attention}{
  The helper functions for sparse attention, by the data class that they are called on, and the computation operations that each helper is built from.}
\end{table}

\mypara{Registry}
The registry has four entry points.
\texttt{ops.define} registers a new operation as a composition of the fundamental operations.
\texttt{ops.transform} registers a value transform from an encode function and a decode function.
\texttt{ops.reducer} registers a reducer.
\texttt{ops.param\_builder} registers how a serving engine builds a \texttt{Param} of a given kind.
\texttt{kv\_method} registers a \name program with its constants (Appendix~\ref{sec:appendix-programs}).

\clearpage

\section{Method Programs}%
\label{sec:appendix-programs}

This appendix lists the \name program of each method in the evaluation (\S\ref{sec:eval}).
Each method is one function, which \texttt{kv\_method} registers with the constants that the evaluation uses: \texttt{update\_period} is the number of decode steps between two runs of the program, and the other keyword arguments are the method's constants.
Each listing lowers to the same method as the code that the evaluation runs.
We leave out the import lines.

\subsection{Long-context token eviction}

\mypara{SnapKV}
The evaluation runs SnapKV's program after the prompt and every 128 decode steps, as the R-KV authors' SnapKV baseline does, instead of only after the prompt.
\begin{lstlisting}[style=mystyle, language=Python]
@kv_method("snapkv", update_period=128, budget=1024, obs=32)
def snapkv(kv: KVView, *, budget: int, obs: int) -> KVView:
    tail: Scalar = smax(0, kv.tokens - obs)
    A: Evidence = kv.queries(window=obs).attn_mass(
        kv.tok[:tail], combine="sum", per="head", smooth=("max", 7)
    )
    keep: Selection = A.topk(
        smax(0, budget - obs),
        domain=kv.tok[:tail],
        fallback=sink_window(4, budget),
    )
    return kv.tok.gather(keep).cat(kv.tok[tail:])
\end{lstlisting}

\mypara{TOVA}
\begin{lstlisting}[style=mystyle, language=Python]
@kv_method("tova", budget=1536)
def tova(kv: KVView, *, budget: int) -> KVView:
    mass: Evidence = kv.queries(window=1).attn_mass(
        kv, combine="sum", per="token"
    )
    recent: KVView = kv.tok[smax(0, kv.tokens - budget) :]
    keep: Selection = mass.topk(budget, domain=kv.tok[:], fallback=recent)
    return kv.tok.gather(keep)
\end{lstlisting}

\mypara{Scissorhands}
\begin{lstlisting}[style=mystyle, language=Python]
@kv_method("scissorhands", budget=1536, drop=128, recent=256)
def scissorhands(kv: KVView, *, budget: int, drop: int, recent: int) -> KVView:
    n: Scalar = kv.tokens
    rs: Scalar = smax(0, n - recent)
    A: Evidence = kv.queries(window=32).attn_mass(
        kv,
        score_mod=lambda s, j, i, p, t: p * t >= 1,
        combine="count",
        per="head",
    )
    older: Scalar = where(n > budget, smax(0, budget - drop - recent), rs)
    keep: Selection = A.topk(
        older, domain=kv.tok[:rs], fallback=sink_window(4, budget)
    )
    return kv.tok.gather(keep).cat(kv.tok[rs:])
\end{lstlisting}

\mypara{PyramidKV}
As for SnapKV, the evaluation runs PyramidKV's program after the prompt and every 128 decode steps.
\begin{lstlisting}[style=mystyle, language=Python]
@kv_method("pyramidkv", update_period=128, budget=1536, beta=20, obs=32)
def pyramidkv(kv: KVView, *, budget: int, beta: int, obs: int) -> KVView:
    obs_start: Scalar = smax(0, kv.tokens - obs)
    low: int = (budget - obs) // beta
    high: int = 2 * (budget - obs) - low
    step: Scalar = (high - low) // smax(1, kv.layers - 1)
    k: Scalar = high - kv.layer_index * step
    mass: Evidence = kv.queries(window=obs).attn_mass(
        kv.tok[:obs_start], combine="sum", per="head", smooth=("max", 7)
    )
    keep: Selection = mass.topk(
        k, domain=kv.tok[:obs_start], fallback=sink_window(4, budget)
    )
    return kv.tok.gather(keep).cat(kv.tok[obs_start:])
\end{lstlisting}

\subsection{Token eviction for long reasoning}

\mypara{TriAttention}
The two tables hold statistics of the model's queries, which an offline calibration computes.
\begin{lstlisting}[style=mystyle, language=Python]
@kv_method("triattention", update_period=128, budget=3072, recent=128)
def triattention(kv: KVView, *, budget: int, recent: int) -> KVView:
    tail: Scalar = smax(0, kv.tokens - recent)
    axes: tuple[str, ...] = ("layer", "head", "query_head", "channel")
    mean_q: Param = Param("table", "triattention_mean", shape=axes)
    spread: Param = Param("table", "triattention_spread", shape=axes)
    score: Evidence = kv.k.map(
        lambda k, m, c: dot(k, m) + dot(pair_norm(k), c),
        mean_q.ahead(tuple(2**i for i in range(17))),
        spread,
    )
    z: Evidence = score.zscore(axis="token").reduce("max", over="query_head")
    keep: Selection = z.topk(smax(0, budget - recent), domain=kv.tok[:tail])
    return kv.tok.gather(keep).cat(kv.tok[tail:])
\end{lstlisting}

\mypara{Random Attention}
\begin{lstlisting}[style=mystyle, language=Python]
@kv_method(
    "random_attention", update_period=64, budget=2048, recent=64, seed=0
)
def random_attention(
    kv: KVView, *, budget: int, recent: int, seed: int
) -> KVView:
    n: Scalar = kv.tokens
    chosen: int = budget - recent
    tail: Scalar = smax(0, n - recent)
    score: Evidence = kv.tok.map(
        lambda layer, head, pos, at, prompt: torch.where(
            pos < torch.clamp(prompt, max=chosen - 1),
            2.0,
            pointwise.uniform(seed, layer, head, pos, at),
        )
    )
    k: Scalar = where(n > budget, chosen, tail)
    keep: Selection = score.topk(k, domain=kv.tok[:tail])
    return kv.tok.gather(keep).cat(kv.tok[tail:])
\end{lstlisting}

\mypara{Expected Attention}
\begin{lstlisting}[style=mystyle, language=Python]
@kv_method(
    "expected_attention",
    update_period=512,
    budget=4096,
    window=128,
    ahead=512,
    sinks=4,
    eps=0.02,
)
def expected_attention(
    kv: KVView, *, budget: int, window: int, ahead: int, sinks: int, eps: float
) -> KVView:
    cand: KVView = kv.tok[sinks:]
    q: QWindow = kv.queries(window=window).ahead(ahead)
    s: Evidence = q.score_reduce(
        kv.k, combine="gaussian_log_mean", over="probe"
    )
    off: Evidence = kv.tok.map(
        lambda pos: torch.where(pos < sinks, -torch.inf, 0.0)
    )
    a: Evidence = (
        s.blend(off, weights=(1, 1)).softmax(axis="token") + eps
    ).log()
    vn: Evidence = kv.v.reduce("l2", over="channel").log()
    keep: Selection = a.blend(vn, weights=(1, 1)).topk(
        smax(0, budget - sinks),
        domain=cand,
        fallback=sink_window(sinks, budget),
    )
    return kv.tok[:sinks].cat(kv.tok.gather(keep))
\end{lstlisting}

\mypara{R-KV}
\begin{lstlisting}[style=mystyle, language=Python]
@kv_method(
    "rkv",
    update_period=128,
    budget=4096,
    obs=8,
    lam=0.1,
    threshold=0.5,
    kernel=7,
)
def rkv(
    kv: KVView,
    *,
    budget: int,
    obs: int,
    lam: float,
    threshold: float,
    kernel: int,
) -> KVView:
    tail: Scalar = smax(0, kv.tokens - obs)
    cand: KVView = kv.tok[:tail]
    q: QWindow = kv.queries(window=obs)
    lse: Evidence = q.score_reduce(
        cand.k, group="max", combine="logsumexp", over="key"
    )
    imp: Evidence = q.score_reduce(
        cand.k,
        group="max",
        combine="mean",
        f=lambda s, j, i, lse: torch.exp(s - lse),
        extras={"lse": (lse, "probe")},
    ).smooth("max", kernel)
    u: KVView = kv.k.unit(eps=1e-8)
    near: Evidence = u.k.score_reduce(
        u.k,
        scale=1,
        exclude_self=True,
        over="key",
        combine=last(lambda s: s > threshold, out="index", none=0),
    )
    similar: Evidence = u.k.score_reduce(
        u.k, scale=1, exclude_self=True, combine="sum", exclude=near
    )
    red: Evidence = (similar / kv.tokens).softmax(axis="token")
    older: Scalar = where(kv.tokens > budget, smax(0, budget - obs), tail)
    keep: Selection = imp.blend(red, weights=(lam, -(1 - lam))).topk(
        older, domain=cand, fallback=sink_window(4, budget)
    )
    return kv.tok.gather(keep).cat(kv.tok[tail:])
\end{lstlisting}

\subsection{Quantization}

\mypara{QuaRot}
\begin{lstlisting}[style=mystyle, language=Python]
@kv_method("quarot_kv4")
def quarot_kv4(kv: KVView) -> KVView:
    R: Param = Param(
        "rotation",
        {"family": "hadamard", "signs": False},
        shape=("channel", "channel"),
    )
    r: KVView = kv.rotate(R)
    lk: Param = r.k.statistic(
        "min", per="head_token", range_max=1 / 0.95, store=torch.float16
    )
    lv: Param = r.v.statistic(
        "min", per="head_token", range_max=1 / 0.95, store=torch.float16
    )
    sk: Param = r.k.statistic(
        "range", per="head_token", range_max=15 / 0.95, store=torch.float16
    )
    sv: Param = r.v.statistic(
        "range", per="head_token", range_max=15 / 0.95, store=torch.float16
    )
    return r.shift(k=lk, v=lv).quantize(
        "uint4", k_scale=sk, v_scale=sv, at="write"
    )
\end{lstlisting}

\mypara{KIVI}
\begin{lstlisting}[style=mystyle, language=Python]
@kv_method("kivi_uint4", R=128, G=32)
def kivi_uint4(kv: KVView, *, R: int, G: int) -> KVView:
    end: Scalar = R * (kv.tokens // R)
    aged: KVView = kv.tok[:end]
    lk: Param = aged.k.statistic(
        "min", per="head_channel", tokens=G, store=torch.float16
    )
    sk: Param = aged.k.statistic(
        "range",
        per="head_channel",
        tokens=G,
        range_max=15.0,
        store=torch.float16,
    )
    lv: Param = aged.v.statistic(
        "min", per="head_token", channels=G, store=torch.float16
    )
    sv: Param = aged.v.statistic(
        "range",
        per="head_token",
        channels=G,
        range_max=15.0,
        store=torch.float16,
    )
    encoded: KVView = aged.shift(k=lk, v=lv).quantize(
        "uint4", k_scale=sk, v_scale=sv, at="write"
    )
    return encoded.cat(kv.tok[end:])
\end{lstlisting}

\mypara{TurboQuant}
\begin{lstlisting}[style=mystyle, language=Python]
@kv_method("turboquant", k_bits=4, v_bits=4, seed=1234)
def turboquant(kv: KVView, *, k_bits: int, v_bits: int, seed: int) -> KVView:
    R: Param = Param(
        "rotation",
        {"family": "hadamard", "seed": seed},
        shape=("channel", "channel"),
    )
    r: KVView = kv.rotate(R)
    nk: Param = r.k.statistic("rms", per="head_token", store=torch.float16)
    nv: Param = r.v.statistic("rms", per="head_token", store=torch.float16)
    return r.quantize(torch.bfloat16, k_scale=nk, v_scale=nv).vq(
        k_codebook=Param("codebook", k_bits, shape=("level",)),
        k_rounding="nearest",
        v_codebook=Param("codebook", v_bits, shape=("level",)),
        v_rounding="nearest",
        at="write",
    )
\end{lstlisting}

\mypara{SAW-INT4}
SAW-INT4 rotates the keys and the values.
\begin{lstlisting}[style=mystyle, language=Python]
@kv_method("saw_int4_kv")
def saw_int4_kv(kv: KVView) -> KVView:
    R: Param = Param(
        "rotation",
        {"family": "hadamard", "signs": False},
        shape=("channel", "channel"),
    )
    r: KVView = kv.rotate(R)
    lk: Param = r.k.statistic("min", per="head_token", store=torch.float32)
    lv: Param = r.v.statistic("min", per="head_token", store=torch.float32)
    sk: Param = r.k.statistic(
        "range", per="head_token", range_max=15.0, store=torch.float32
    )
    sv: Param = r.v.statistic(
        "range", per="head_token", range_max=15.0, store=torch.float32
    )
    return r.shift(k=lk, v=lv).quantize(
        "uint4", k_scale=sk, v_scale=sv, at="write"
    )
\end{lstlisting}

\subsection{Non-prefix reuse}

\mypara{CacheBlend}
The deviation and the number of recomputed tokens follow the CacheBlend authors' code.
\begin{lstlisting}[style=mystyle, language=Python]
@kv_method("cacheblend", recompute_kernel={"vllm": "flex"}, frac=16)
def cacheblend(kv: KVView, *, frac: int) -> KVView:
    base: KVView = kv.reuse_cached(sources=("prefix", "segments"))
    D: Evidence = base.probe_deviation(
        metric=lambda old, new: dot(new.v - old.v, new.v - old.v),
        layers=1,
        per="token",
        write_back=True,
    )
    hot: Selection = D.topk((base.tokens - 1) * frac // 100, domain=base)
    return base.refresh(hot)
\end{lstlisting}

\subsection{Sparse attention}

\mypara{Quest}
The program follows Vortex's form of Quest: one ranked list of token groups for each KV head, and the first group and the last two groups are always read.
\begin{lstlisting}[style=mystyle, language=Python]
@kv_method(
    "quest",
    selector_kernel={"score": "tensor_core", "select": "top16"},
    top=61,
    sinks=16,
    local=16,
    block=16,
)
def quest(
    kv: KVView, *, top: int, sinks: int, local: int, block: int
) -> KVView:
    n: Scalar = kv.tokens
    head: Scalar = smin(sinks, n)
    tail: Scalar = smax(block * ((n - 1 - local) // block), head)
    choice: Selection = kv.queries(window=1).against(
        kv.k.extrema(group_size=block),
        score="quest_minmax",
        top=top,
        per="head",
        reduce="max",
    )
    return kv.attend_select(
        choice, always=sel.cat(sel.arange(0, head), sel.arange(tail, n))
    )
\end{lstlisting}

\end{document}